%% file: iclr2027_conference.tex
\documentclass{article} % For LaTeX2e
\usepackage{iclr2027_conference,times}

\input{math_commands.tex}

\usepackage{hyperref}
\usepackage{url}
\usepackage{multirow}
\usepackage{graphicx} 
\usepackage{algorithm}
\usepackage{algorithmic}
\usepackage{subcaption}
\usepackage{xcolor}
\usepackage{wrapfig}
\usepackage{amsmath,amssymb,mathtools}

\usepackage{array}
\usepackage{booktabs}

\title{Structure-aware Compression Diffusion Models}

\author{
Bohui~An$^{1,2}$,
Sinno~Jialin~Pan$^{3}$,
Zhongqi~Lu$^{1,2}$\thanks{Corresponding author.} \\[5pt]
$^{1}$Hainan Institute of China University of Petroleum (Beijing), Sanya, Hainan, China \\[2pt]
$^{2}$College of Artificial Intelligence,
China University of Petroleum-Beijing, China \\[2pt]
$^{3}$Department of Computer Science and Engineering, \\
\phantom{$^{3}$}The Chinese University of Hong Kong, China \\[5pt]
\texttt{2024211271@student.cup.edu.cn}, \\
\texttt{sinnopan@cuhk.edu.hk},
\texttt{zhongqi@cup.edu.cn}
}

\iclrfinalcopy % Uncomment for camera-ready version, but NOT for submission.
\begin{document}

\maketitle

\begin{abstract}
The conventional reverse diffusion process focuses on the log-likelihoods based denoising, which may neglect the intrinsic laws in the natural world. In this work, we propose the Structure-aware Compression Diffusion Models (SCDM), with a novel reverse diffusion process that enforces the lifting and compression operation towards learning the low-dimensional structures of the original data. Our SCDM outperforms the conventional diffusion models on both physical datasets and image datasets. Besides, the experiments demonstrate that the low-dimensional structures learned by SCDM align well with scientific theories in several physical data generation tasks.
\end{abstract}

\section{Introduction}
\label{s1}
\begin{wrapfigure}{r}{0.55\linewidth}
  \centering
  \captionsetup{font=small}
  \includegraphics[
    width=\linewidth,
    trim=4cm 16.5cm 4cm 2.6cm,
    clip
  ]{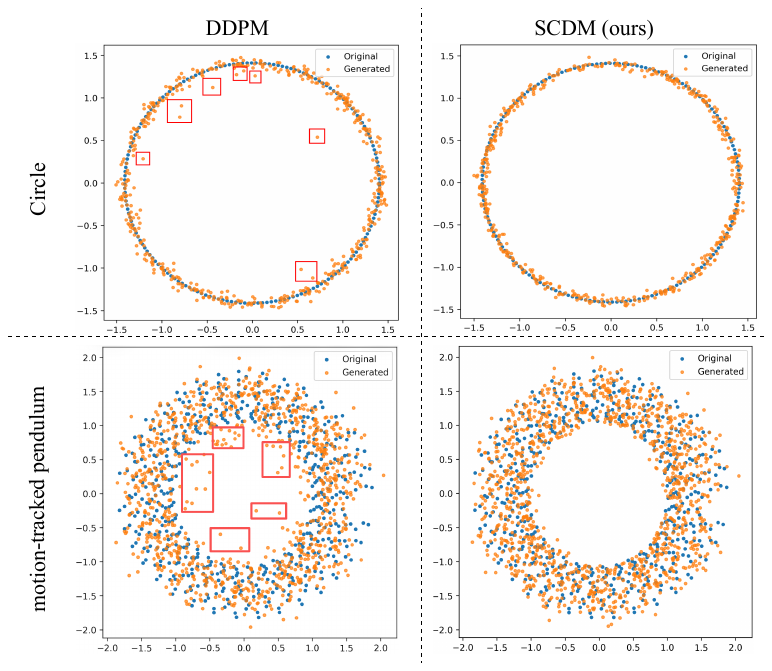}
  \caption{Comparison of the DDPM and our SCDM on two toy generation tasks with clear physical meanings. The red boxes mark the improperly generated samples. Given the same training data (blue dots) and the same learning epochs, the generated samples (orange dots) visualize the advantage of our SCDM over the conventional DDPM.}
  \label{fig1}
\end{wrapfigure}

Diffusion models have emerged as a powerful class of generative models to generate synthetic samples from the learned data distributions, advancing the data synthesis in the field of computer vision~\citep{sohl2015deep,song2022denoisingdiffusionimplicitmodels,song2020score,dhariwal2021diffusion}. These successes suggest the great potential to build a data recovery model along with the denoising process. However, a conventional reverse diffusion process merely overfits a data denoising objective. In the scenarios, the conventional denoising objective function does not explicitly encourage the model to preserve the underlying low-dimensional structures. As shown in Figure~\ref{fig1}, we compare the generation results of a representative diffusion model, DDPM \citep{ho2020denoisingdiffusionprobabilisticmodels}, and our Structure-aware Compression Diffusion Model (SCDM) on two structured datasets: the circle dataset in $(x,y)$ space and the motion-tracked pendulum dataset in $(\theta,\omega)$ space.

%In the scenarios where low-dimensional structures may arise in many real-world data domains, the conventional denoising objective function does not explicitly encourage the model to preserve such structures.

The underlying physical processes are governed by a small number of low-dimensional structures and interactions \citep{Schmidt2009,Brunton_2016}. For example, we could observe plenty of data from a swinging pendulum experiment, but all observations should be governed by a second-order ordinary differential equation with finite variables. For scientists to find these concise yet powerful analytical low-dimensional structures, theories are derived from observations, which subsequently guide the induction of hypothesis and further inferences. In this work, we explore the possibility to train a generative model that is implicitly restricted by the learned low-dimensional structures, in imitation of the scientists' induction and inference process. The learned generative model could be further used to generate robust and reliable synthetic data.

We propose the Structure-aware Compression Diffusion Models (SCDM), which integrates diffusion models with representation learning. In contrast to the conventional diffusion models, the SCDM introduces a compression objective during the reverse diffusion process. The intuition is that the diffused data should be denoised under some low-dimensional structures, so that the recovered data could be robust. Our SCDM leverages the conventional diffusion model's capabilities of data recovery, while simultaneously aligning with scientific hypotheses of the low-dimensional structures. 

\begin{figure}[t]
\centering
\includegraphics[width=0.85\textwidth,trim=0 15.2cm 0 1.2cm,clip]{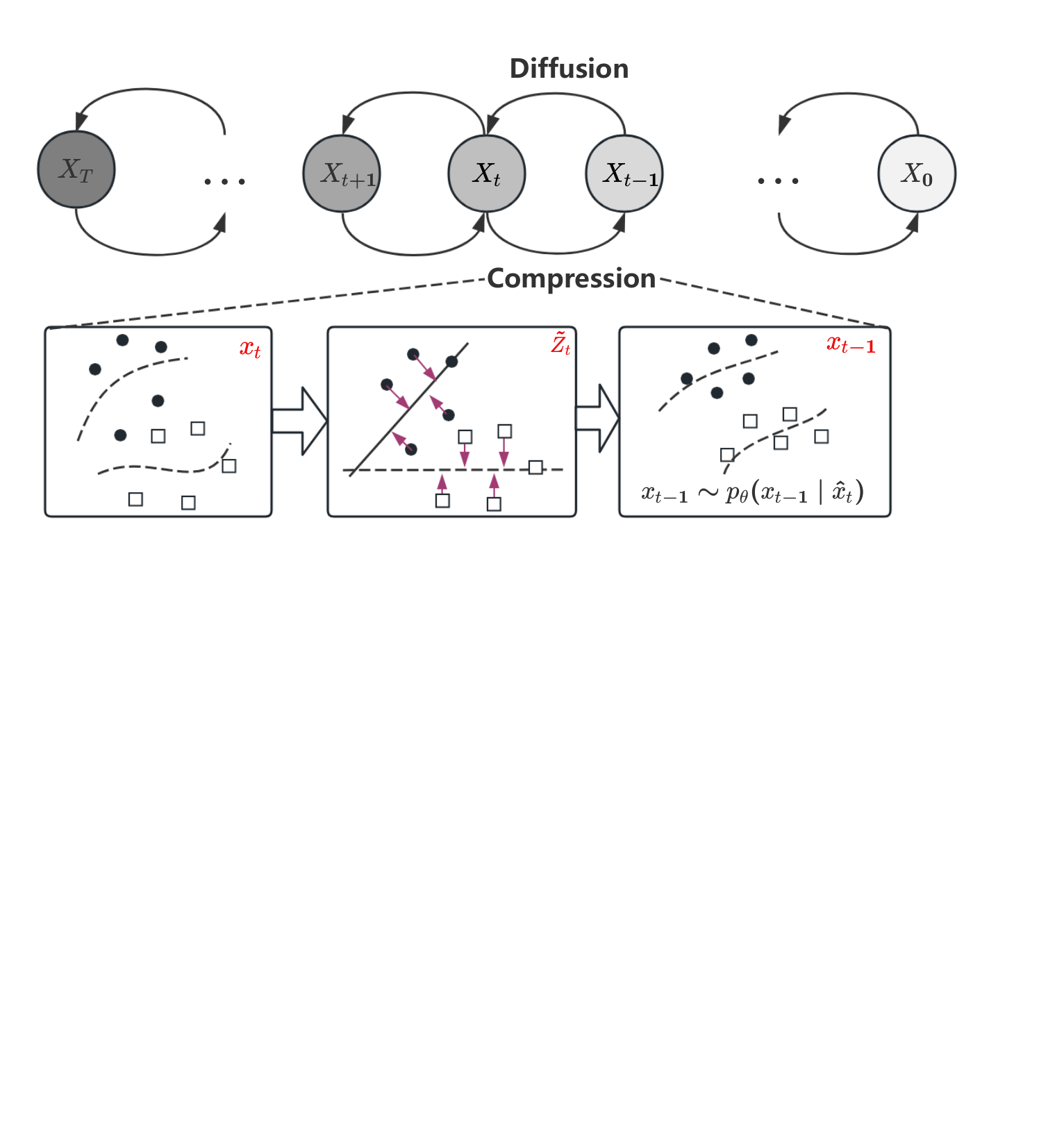}
\caption{
Overview of the process in the Structure-aware Compression Diffusion Models (SCDM). 
The forward arrow illustrates the conventional diffusion process, where $x_0$ is gradually corrupted into $x_T$ by successive noise injection. 
In contrast to the standard reverse process, the backward arrow illustrates a compression-guided reverse process, where structured representations $\tilde Z_t$ are constructed to guide denoising from $x_t$ to $x_{t-1}$.
}
\label{fig2}
\end{figure}
%上边这个图减小
Figure~\ref{fig2} illustrates the SCDM, which consists of two processes: a conventional forward diffusion process that progressively adds noise to original data $x_0 \rightarrow x_T$, and a novel compression process that iteratively removes noise by uncovering the low-dimensional structures underlying the data. Specifically, during the compression process, the noisy representation $x_t$ is projected onto a learnable low-dimensional subspace to obtain a structure-aware representation $\tilde Z_t$. Representation $\tilde Z_t$ is then fed into the denoising network to predict the noise and guide the reverse diffusion step.

The contributions of this paper are two-fold:
\begin{itemize}
\item We introduce Structure-aware Compression Diffusion Models (SCDM), a novel framework that integrates structure-aware representation into diffusion modeling, restricting the reverse process to learn the low-dimensional structures.% and generate samples with improved structural consistency.
\item Empirical results on physical data synthesis demonstrate that the low-dimensional structures learned by SCDM are well aligned with scientific theories. Besides, SCDM also exhibits robustness when the training data is partially corrupted.
\end{itemize}

\section{Related Work}
\subsection{Structural Priors for Scientific Data}
In scientific domains, observations are often governed by a limited number of underlying mechanisms~\citep{Holmes_Lumley_Berkooz_1996,schmid2010dynamic,kutz2016dynamic}. Human motion data can often be summarized by a small set of coordinated movement patterns, while physical dynamical systems are frequently controlled by a few essential state variables~\citep{lee2006human, Brunton_2016}. Similarly, robotics, sensing, and biological measurements often evolve on low-dimensional manifolds induced by system constraints or latent organizational principles~\citep{rhodes2024learning,carvalho2007interactive,safonova2004synthesizing}. To recover these underlying structures from observations, classical methods such as dictionary learning, sparse approximation, and subspace-based modeling~\citep{Olshausen1996,article,mairal2009online,4483511,elhamifar2013sparsesubspaceclusteringalgorithm} exploit such structural regularities by representing high-dimensional observations with a limited set of basis elements, sparse coefficients, or low-dimensional subspaces.

\subsection{Guided and Constrained Diffusion Models}
\noindent 
Classifier guidance improves conditional sample fidelity by injecting classifier gradients into the reverse process, while classifier-free guidance achieves a similar effect without training a separate classifier~\citep{ho2022classifier,dhariwal2021diffusion,han2022card}. 
Beyond semantic guidance, ILVR~\citep{choi2021ilvr} refines the denoising trajectory using low-frequency information from a reference image, enabling training-free conditional generation. 
In scientific machine learning, constrained diffusion methods incorporate physics-based priors or observational constraints to improve physical consistency, including PDE-guided diffusion, Physics-Informed Diffusion Models (PIDM), and diffusion models for PDE simulations under partial observation~\citep{Shu_2023,bastek2025physicsinformeddiffusionmodels,NEURIPS2024_29748445}.

\subsection{Structured Representation Learning for Diffusion Models}
\noindent
Learning compact representations has become an important strategy for improving the efficiency and effectiveness of diffusion models~\citep{kingma2022autoencodingvariationalbayes,Kingma_2019,karras2019style,brock2018large,zheng2025diffusion,kim2024diffusion}. 
A common direction is to perform diffusion in a learned latent space. 
For example, LSGM combines variational autoencoders with score-based generative modeling, while LDM first compresses images into a perceptual latent space and then performs diffusion in this lower-dimensional representation space~\citep{vahdat2021scorebasedgenerativemodelinglatent,rombach2022highresolutionimagesynthesislatent}. 
Another direction treats diffusion models as representation learners. 
Diffusion Autoencoders learn semantic representations with an encoder and use a diffusion model to decode stochastic details, while SODA introduces a bottleneck representation to guide denoising-based view generation~\citep{preechakul2022diffusionautoencodersmeaningfuldecodable,hudson2023sodabottleneckdiffusionmodels}. Different from these methods, we integrate representation learning into the denoising process itself, allowing the model to progressively learn the intrinsic compact structure of the input data.

%These studies suggest that intermediate representations can play an important role not only in reducing computational cost, but also in guiding the denoising process toward semantically or structurally meaningful generation.

\section{Preliminary}
\subsection{Denoising Diffusion Probabilistic Models}
Denoising Diffusion Probabilistic Models (DDPM)~\citep{ho2020denoisingdiffusionprobabilisticmodels} are a class of generative models, which consists of a forward and a reverse diffusion process.  In the forward process, Gaussian noise is gradually added to the clean data $x_0$ over $T$ timesteps, forming a Markov chain:
\begin{equation}
    q(x_{1:T} \mid x_0) = \prod_{t=1}^T q(x_t \mid x_{t-1}),
\end{equation}
where $q(x_t \mid x_{t-1}) = \mathcal{N}(x_t; \sqrt{\alpha_t} \, x_{t-1}, \beta_t \mathbf{I})$, $\alpha_t$ and $\beta_t$ denote the variance-preserving noise schedule parameters. The reverse process aims to denoise $x_t$ back to $x_0$ by learning a noise prediction network $\epsilon_\theta(x_t, t)$. The training objective is to minimize the discrepancy between the true noise $\boldsymbol{\epsilon} \sim \mathcal{N}(\mathbf{0}, \mathbf{I})$ and the predicted noise, formulated as:   
\begin{equation}
\mathcal{L} = \mathbb{E}_{\mathbf{x}_0,\, \boldsymbol{\epsilon},\, t} \left[ 
\left\| \boldsymbol{\epsilon} - \boldsymbol{\epsilon}_\theta\left( 
\sqrt{\bar{\alpha}_t} \, \mathbf{x}_0 + \sqrt{1 - \bar{\alpha}_t} \, \boldsymbol{\epsilon},\, t 
\right) \right\|^2 
\right],
\label{DDPM}
\end{equation}
where $\bar{\alpha}_t = \prod_{s=1}^{t} \alpha_s$ is the cumulative product of noise schedules. New samples are generated by starting from pure Gaussian noise and iteratively applying the reverse denoising process.

%The variable $x_t$ serves two roles. On the one hand, it originates from a forward encoding of $x_0$ and thus carries task-relevant information entangled with noise. On the other hand, it acts as the initial condition for reconstructing $x_0$ during reverse denoising. 

\subsection{Compression via sparse rate reduction}
Motivated by the idea that effective representations should capture essential structure while discarding redundancy~\citep{Brunton_2016}, sparse rate reduction (CRATE)~\citep{yu2023whiteboxtransformerssparserate} is primarily designed to learn discriminative representations from data containing multiple semantic structures. It assumes that token representations $z_i\in Z$ lie in a mixture of low-dimensional Gaussian subspaces with bases $\{U_j\}_{j=1}^{N}$, and optimizes the representation function $Z=f(X)$ by:
\begin{equation}
\max_{f \in \mathcal{F}} \, \mathbb{E}_Z \left[ R(Z) - R^c(Z; U_{[N]}) - \lambda \|Z\|_0 \right],
\end{equation}
where $R(Z)$ denotes the total coding cost of $Z$, $R^c(Z;U_{[N]})$ 
is the coding rate under a mixture of $N$ low-dimensional Gaussian subspaces, and $\|Z\|_0$ encourages sparsity. This coding-rate reduction promotes compact and discriminative representations across different subspaces and is fully mathematically interpretable. Inspired by this principle, we adopt rate-based compression as a structural prior. Unlike CRATE, however, our objective is to capture the common underlying dynamical laws shared by samples, and thus we employ a single shared low-dimensional subspace.

%To realize the above objective, CRATE designs the representation function as a composition of multiple sparse transformation layers. Each layer performs two coupled operations: a compression step, implemented via Multi-Subspace Self-Attention (MSSA), which projects representations onto multiple low-dimensional subspaces according to attention weights; and a sparsification step, implemented via the Iterative Shrinkage-Thresholding Algorithm (ISTA), which applies soft-thresholding to retain salient components.

%In the diffusion modeling setting, our goal is not to pursue extreme sparsity in a purely numerical sense. Instead, we aim to endow the reverse denoising process with stronger structure-awareness, so that the model can still capture the low-dimensional structures of samples under noise perturbation. Based on this motivation, we no longer emphasize explicit ISTA-style sparse updates, but instead retain the core idea of projecting features into low-dimensional subspace. 

\section{Methodology}
\subsection{Model framework}
From the forward diffusion process, the noisy sample at timestep $t$ is given by
\begin{equation}
    x_t = \sqrt{\bar\alpha_t}\,x_0 + \sqrt{1-\bar\alpha_t}\,\varepsilon,
    \qquad \varepsilon \sim \mathcal{N}(\mathbf{0}, \mathbf{I}).
    \label{eq:forward}
\end{equation}
Hence, taking the conditional expectation with respect to $x_t$, we have
\begin{equation}
\begin{aligned}
    \mathbb{E}\big[\varepsilon \,\big|\, x_t]
    = \mathbb{E}\Big[
        \frac{x_t - \sqrt{\bar\alpha_t}\,x_0}{\sqrt{1-\bar\alpha_t}}
        \,\Big|\, x_t] 
    = \frac{1}{\sqrt{1-\bar\alpha_t}}
       \Big(
           x_t
           - \sqrt{\bar\alpha_t}\,
             \mathbb{E}[x_0 \mid x_t]
       \Big).
\end{aligned}
\label{eq:eps_cond_exp}
\end{equation}

The quantity of interest is precisely the structural information in $x_t$ that determines the posterior mean $\mathbb{E}[x_0 \mid x_t]$. Consequently, as long as a representation extracted from $x_t$ preserves the low-dimensional structures of $x_0$ that govern $\mathbb{E}[x_0 \mid x_t]$, it is sufficient for accurate $\varepsilon$-prediction as well.

\begin{figure}[t]
\centering
\includegraphics[width=0.85\textwidth,trim=0 12.5cm 0 1cm,clip]{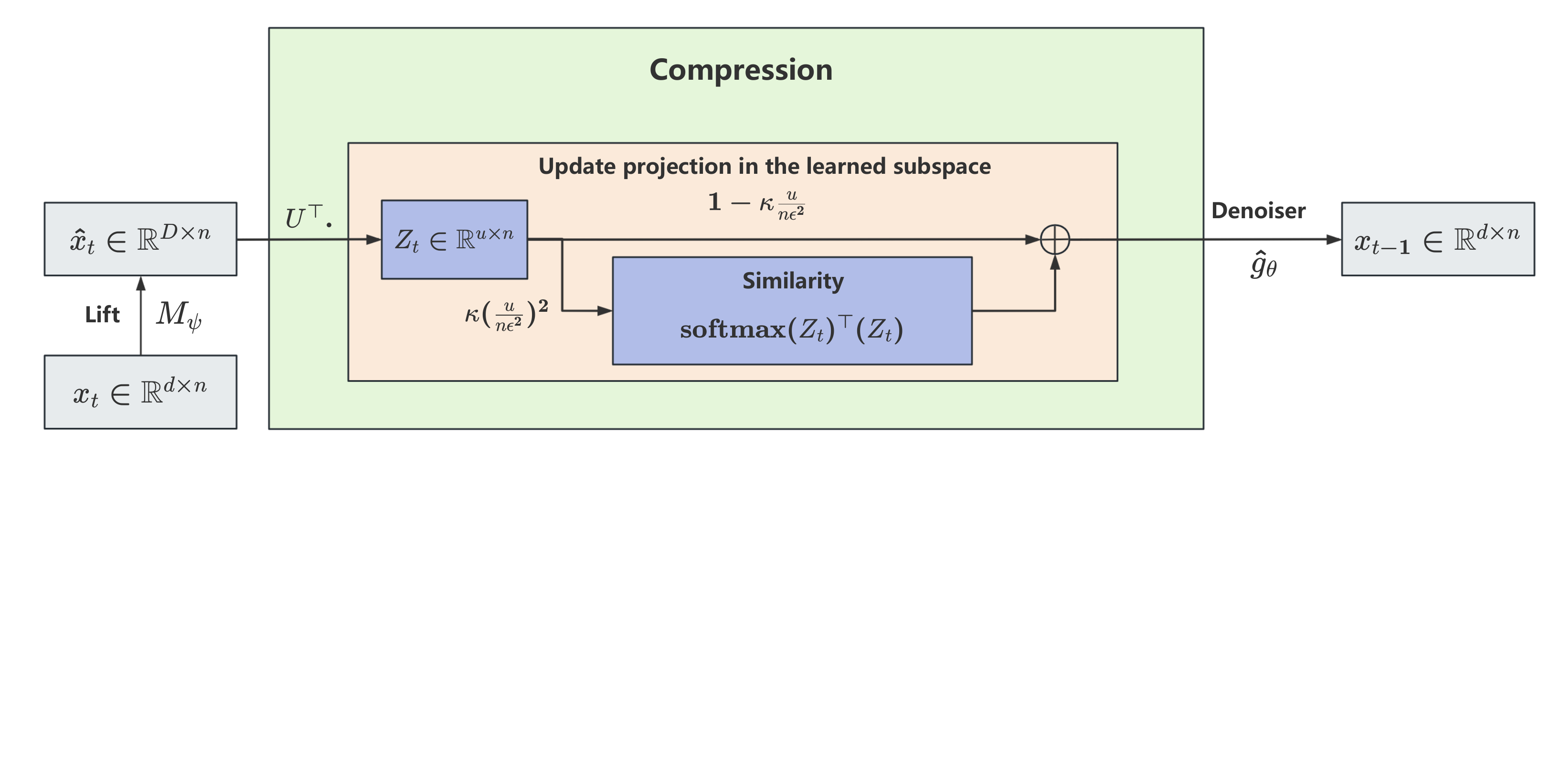}
\caption{
Overview of the structure-aware compression module in SCDM.
}
\label{fig3}
\end{figure}

%To this end, we introduce a structure-aware module (as illustrated in Fig.~\ref{fig3}), and embed it into the reverse diffusion process. This leads to our Structure-aware Compression Diffusion Model (SCDM).

Motivated by the above observation, we seek a representation transformation that extracts from $x_t$ the low-dimensional structures of $x_0$ relevant to predicting $\varepsilon$ (as illustrated in Fig.~\ref{fig3}). However, the intrinsic dimensionality and form of an appropriate denoising representation are generally unknown a priori. Likewise, it is unclear which features or feature combinations are most informative for noise prediction. We therefore use lifting to map the observations into a redundant feature space containing richer nonlinear combinations of the original variables. As the number of the lifted dimensions increases, there is higher probability to come up with more helpful combined features that is aligned with the nature of the tasks.

Specifically, let $x_t \in \mathbb{R}^{d \times n}$ denote the noisy representation at diffusion timestep $t$, where $d$ denotes the feature dimension of each sample and $n$ is the number of samples. Inspired by prior works that learn high-dimensional embeddings for structured modeling~\citep{qian2020lift,Lusch2018,takeishi2017learning}, we use a simple neural network to lift the original noisy state into a higher-dimensional feature space:
\begin{equation}
    \hat{x}_t = M_\psi(x_t), \quad M_\psi:\mathbb{R}^{d}\rightarrow\mathbb{R}^{D},
\end{equation}
where $D$ is the lifted feature dimension and $\psi$ denotes the learnable parameters of the lifting network. This lifting operation provides a redundant feature space in which the intrinsic low-dimensional structure of the noisy representation can be more easily identified. We typically choose a relatively large lifted dimension $D$ to avoid a high-variance latent space. The robustness of this setting is further verified in the Section~\ref{lift}.

\begin{algorithm}[t]
\caption{Training and Sampling Procedure of SCDM}
\begin{algorithmic}[1]
\STATE \textbf{Training Phase}
\STATE Sample $x_0$, $t\sim\mathrm{Uniform}\{1,\dots,T\}$, and $\varepsilon\sim\mathcal{N}(\mathbf{0}, \mathbf{I})$
\STATE $x_t \gets \sqrt{\bar\alpha_t}\,x_0 + \sqrt{1-\bar\alpha_t}\,\varepsilon$ 
\hfill $\triangleright$ Forward diffusion
\STATE $\hat x_t \gets M_\psi(x_t)$ 
\hfill $\triangleright$ Lift $x_t$ into the higher-dimensional feature space
\STATE $Z_t \gets U^\top \hat x_t$ 
\hfill $\triangleright$ Project onto the learned subspace
\STATE $\tilde Z_t \gets Z_t\left[\left(1-\kappa\frac{u}{n\epsilon^2}\right)I+\kappa\left(\frac{u}{n\epsilon^2}\right)^2\operatorname{softmax}\!\left(Z_t^\top Z_t\right)
\right]$ 
\hfill $\triangleright$ compression using ~\eqref{eq:xt_tilde_approx3}
\STATE $\hat\varepsilon \gets \hat g_\theta(\tilde Z_t,t)$ 
\hfill $\triangleright$ Noise prediction
\STATE $(\psi,\theta,U) \gets (\psi,\theta,U)-\eta\,\nabla_{\psi,\theta,U}\|\varepsilon-\hat\varepsilon\|_2^2$ 
\hfill $\triangleright$ Joint optimization using \eqref{eq16}

\STATE \textbf{Sampling Phase}
\STATE $x_T \sim \mathcal{N}(\mathbf{0}, \mathbf{I})$ 
\hfill $\triangleright$ Initialize from Gaussian prior
\FOR{$t=T$ \TO $1$}
    \STATE $\hat x_t \gets M_\psi(x_t)$ 
    \hfill $\triangleright$ Lift $x_t$ into the higher-dimensional feature space
    \STATE $Z_t \gets U^\top \hat x_t$ 
    \hfill $\triangleright$ Project onto the learned subspace
    \STATE $\tilde Z_t \gets Z_t\left[\left(1-\kappa\frac{u}{n\epsilon^2}\right)I+\kappa\left(\frac{u}{n\epsilon^2}\right)^2\operatorname{softmax}\!\left(Z_t^\top Z_t\right)
\right]$ 
    \hfill $\triangleright$  compression using \eqref{eq:xt_tilde_approx3}
    \STATE $\hat\varepsilon \gets \hat g_\theta(\tilde Z_t,t)$ 
    \hfill $\triangleright$ Predict current noise
    \STATE $\displaystyle
    \mu_\theta \gets
    \frac{1}{\sqrt{\alpha_t}}
    \left(
    x_t-\frac{\beta_t}{\sqrt{1-\bar\alpha_t}}\,\hat\varepsilon
    \right)$ 
    \hfill $\triangleright$ Reverse-process mean
    \STATE $\gamma \sim \mathcal{N}(\mathbf{0}, \mathbf{I})$ \textbf{if} $t>1$ \textbf{else} $\gamma \gets 0$ 
    \hfill $\triangleright$ Reverse-step stochasticity
    \STATE $x_{t-1} \gets \mu_\theta + \sigma_t\gamma$ 
    \hfill $\triangleright$ One-step reverse update using \eqref{eq13}
\ENDFOR
\RETURN $x_0$
\end{algorithmic}
\label{al}
\end{algorithm}

To capture low-dimensional structure from $\hat x_t$, we introduce a learnable subspace basis matrix $U \in \mathbb{R}^{D \times u}$, where $u$ is the subspace dimension. The projected representation is given by $Z_t=U^\top \hat x_t \in \mathbb{R}^{u \times n}$. The subspace $U$ is jointly optimized with the denoising model parameters. Although the learned subspace $U$ captures denoising-relevant directions, the projected representation $Z_t$ may still contain redundant and highly correlated variations. 
A desirable representation should be compact and non-redundant. We use the lossy coding rate \citep{chan2021redunetwhiteboxdeepnetwork} to measure how many degrees of freedom are required to encode the projected noisy representation $Z_t$ up to precision $\epsilon>0$:
\begin{equation}
R(Z_t)
=
\frac{1}{2}
\log\det\!\left(
I+\frac{u}{n\epsilon^2}Z_t^\top Z_t
\right).
\end{equation}
A lower coding rate indicates that the representation can be described more compactly within the subspace. Accordingly, we compress $Z_t$ by moving it along the negative gradient direction of the coding-rate objective:
\begin{equation}
\tilde Z_t=Z_t - \kappa \nabla_{Z_t} R(Z_t)=Z_t-\kappa\frac{u} {n\epsilon^2} Z_t\left(
I+\frac{u}{n\epsilon^2}Z_t^\top Z_t
\right)^{-1},
\label{grad}
\end{equation}
where $\kappa$ is learning rate. Computing the inverse $\left(I+\frac{u}{n\epsilon^2}Z_t^\top Z_t\right)^{-1}$ is expensive~\citep{chan2021redunetwhiteboxdeepnetwork}. Following CRATE~\citep{yu2023whiteboxtransformerssparserate}, we approximate $\nabla_{Z_t} R(Z_t)$ with the first order term of its von Neumann expansion as:
\begin{align}
\nabla_{Z_t} R(Z_t)
&\;\approx\;
\frac{u}{n\epsilon^2}Z_t
\;-\;
\left(\frac{u}{n\epsilon^2}\right)^2
Z_t\,
\operatorname{softmax}\!\bigl(Z_t^\top Z_t\bigr).
\label{eq:grad_approx}
\end{align}
The $\operatorname{softmax}\!\bigl(Z_t^\top Z_t\bigr)$ introduces similarity-aware interactions among projected samples through normalized pairwise similarity weights, allowing samples to share information in the learned subspace.

Therefore, we can rewrite \eqref{grad} as
\begin{equation}
\begin{aligned}
\tilde Z_t
&\approx Z_t-\kappa\frac{u}{n\epsilon^2}Z_t
+\kappa\left(\frac{u}{n\epsilon^2}\right)^2
Z_t\,
\operatorname{softmax}\!\bigl((Z_t)^\top(Z_t)\bigr)\\
&=Z_t\left[\left(1-\kappa\frac{u}{n\epsilon^2}\right)I+\kappa\left(\frac{u}{n\epsilon^2}\right)^2\operatorname{softmax}\!\left(Z_t^\top Z_t\right)
\right].
\label{eq:xt_tilde_approx3}
\end{aligned}
\end{equation}

Finally, we feed the refined representation $\tilde Z_t$ into the denoising network $\hat g_\theta(\tilde Z_t,t)$. Then the reverse diffusion step follows the standard DDPM parameterization:
\begin{align}
x_{t-1} \sim p_\theta(x_{t-1}\mid x_t, \tilde Z_t)=\mathcal{N}\!\left(\mu_\theta(\tilde Z_t,t),\sigma_t^2 \mathbf{I}\right),
\label{eq13}
\end{align}

where $\mu_\theta(\tilde Z_t,t)=\frac{1}{\sqrt{\alpha_t}}
\left(
x_t-\frac{\beta_t}{\sqrt{1-\bar{\alpha}_t}}\hat g_\theta(\tilde Z_t,t)
\right).$ During training, the parameters of the lifting network $\psi$, the subspace $U$, and the denoising network $\theta$ are jointly optimized under the standard noise prediction objective:
\begin{equation}
\mathcal{L}
=
\min_{\theta,\psi,U}
\mathbb{E}_{x_0,\varepsilon,t}
\left[
\left\|
\varepsilon -
\epsilon_{\theta}
\left(
C_{\kappa}
\left(
U^{\top}\phi_{\psi}(x_t)
\right),t
\right)
\right\|_2^2
\right],
\label{eq16}
\end{equation}
where $C_{\kappa}$ denotes the coding-rate compression operator refer to \eqref{eq:xt_tilde_approx3}.

\begin{table*}[t]
\centering
\small
\setlength{\tabcolsep}{5pt}
\caption{Sampling performance across seven motion datasets. 
CT: unit circle; DL: double linear oscillator; LA: single linear oscillator; 
PA: pendulum angular; PC: pendulum Cartesian; 
LH: single linear oscillator without acceleration; PH: pendulum angular without acceleration.}
\begin{tabular}{l l c c c c c c c}
\hline
\textbf{Metric} & \textbf{Model} & \textbf{CT} & \textbf{DL} & \textbf{LA} & \textbf{PA} & \textbf{PC} & \textbf{LH} & \textbf{PH} \\
\hline
\multirow{5}{*}{RMAE ($\times 10^{-2}$)} 
    & SCDM & \textbf{1.37} & 19.81 & \textbf{24.59} & \textbf{33.76} & 49.44 & \textbf{10.17} & \textbf{27.41} \\
    & DDPM & 4.00 & 19.99 & 26.67 & 35.21 & 47.38 & 10.29 & 28.05 \\
    & DDIM & 4.01 & 20.09 & 33.02 & 49.12 & 62.19 & 11.06 & 31.41 \\
    & SDD  & 2.67 & \textbf{19.64} & 26.06 & 72.85 & \textbf{43.78} & 10.44 & 27.65 \\
    & PIDM & 2.27 & 54.69 & 52.23 & 77.40 & 64.16 & - & - \\
\hline
\multirow{5}{*}{MDN \%CE} 
    & SCDM & \textbf{4.14} & \textbf{6.78} & \textbf{7.54} & \textbf{1.95} & \textbf{3.49} & \textbf{0.94} & \textbf{2.67} \\
    & DDPM & 7.21 & 7.09 & 8.61 & 3.47 & 6.97 & 7.57 & 3.64 \\
    & DDIM & 18.15 & 38.58 & 33.76 & 17.95 & 40.87 & 31.16 & 37.86 \\
    & SDD  & 4.76 & 12.57 & 14.63 & 2.49 & 15.08 & 5.84 & 4.44 \\
    & PIDM & 11.13 & 81.26 & 10.46 & 13.95 & 3.71 & - & - \\
\hline
\multirow{5}{*}{\%VFE}     
    & SCDM & \textbf{+0.05} & \textbf{-0.02} & +1.64 & +4.33 & \textbf{+1.51} & +1.21 & +1.29 \\
    & DDPM & +0.39 & +0.07 & \textbf{-1.09} & \textbf{+0.41} & +8.38 & \textbf{+0.49} & \textbf{-0.65} \\
    & DDIM & +0.34 & +1.08 & +9.98 & +28.36 & +54.77 & +6.23 & +22.12 \\
    & SDD  & -0.05 & -1.14 & -1.25 & -1.85 & +8.44 & +1.59 & +1.68 \\
    & PIDM & +2.74 & -5.66 & -6.17 & -17.17 & -36.24 & - & - \\
\hline
\end{tabular}
\label{tab1}
\end{table*}

\section{Experiment}

\subsection{ Performance of Our SCDM }
\label{s5.1}
\textbf{Physical Datasets}
The datasets are from the Supporting Online Material (SOM) \footnote{\url{http://www.sciencemag.org/cgi/content/full/324/5923/81/DC1}} of \citep{Schmidt2009}. These data were recorded on standard tabletop mechanics setups (air track oscillators and single and double pendulum rigs) using video tracking.

 To be consistent, we follow the conventional symbol noting system in Physics. We test on six scenarios:
(1) double linear oscillator (DL), recorded $(x_1,x_2,v_1,v_2)$ on 495 points;
(2) single linear oscillator (LA), recorded $(x,v,a)$ on 870 points;
(3) pendulum in angular coordinates (PA), recorded $(\theta,\omega,\alpha)$ on 556 points;
(4) pendulum in Cartesian coordinates (PC), recorded $(x,y)$ on 600 points. To further examine the performance of the model when explicit physical information is incomplete, we additionally introduce two reduced datasets without acceleration:
(5) single linear oscillator without acceleration (LH), recorded $(x,v)$ on 870 points;
(6) pendulum in angular coordinates without acceleration (PH), recorded $(\theta,\omega)$ on 556 points.

%Notice that only the LA and the PA provided the acceleration $a$ variables, while the others do not provide acceleration variables and therefore do not directly support the construction of motion equations.

The data are normalized to zero mean and unit variance before training. 
For SCDM, the noisy input $x_t$ is first lifted to a 64-dimensional latent representation $X_t$ through a simple learnable lifting network. The diffusion process adopts the cosine $\beta$-schedule $(T=1000$, $\beta_1\approx10^{-5}$ to $\beta_T\approx0.02)$. The Fourier embedding of timestep $t$ is concatenated with $\widetilde{X}_t$ and passed through a three-layer GELU-MLP decoder to predict the noise. AdamW was adopted in training ($lr = 1e-3$, $wd = 1e-4$). EMA (decay = 0.995) was introduced to enhance the stability.

\textbf{Baselines.} We compared our SCDM with four baselines.
\textbf{DDPM}~\citep{ho2020denoisingdiffusionprobabilisticmodels} is a classical probabilistic diffusion model, which adopts a forward Markov noising process and learn a reverse denoising model for generation.
\textbf{DDIM}~\citep{song2022denoisingdiffusionimplicitmodels} is a non-Markovian deterministic variant of DDPM that accelerates sampling. 
\textbf{SDD}~\citep{ostheimer2025sparsedatagenerationusing} augments each dimension with a binary sparsity bit that is diffused alongside the data. \textbf{PIDM}~\citep{bastek2025physicsinformeddiffusionmodels} augments diffusion with physics-informed residuals to enforce governing equations, providing a complementary form of inductive bias. 
%In our experiments, the corresponding dynamical relations are adopted as prior constraints wherever is necessary.

To verify the correctness of the generated data, we use three established metrics \citep{bastek2025physicsinformeddiffusionmodels}: average radius absolute error ($R_{\text{MAE}}$), center offset percentage ($\text{MDN}\%\text{CE}$), and area error percentage ($\%~\text{VFE}$). All methods share the same MLP-based denoising backbone for fair comparison. The results are summarized in Table~\ref{tab1}. SCDM demonstrates strong overall performance and obtains the best results on a majority of datasets across multiple evaluation metrics. On the PC dataset, the decaying pendulum motion leads to a strongly nonuniform sample distribution, with substantially fewer observations near the outer endpoints (see Appendix Figure~\ref{fig:ddpm_scdm_qualitative}), which partly accounts for the observed RMAE difference. Nevertheless, SCDM achieves the best MDN \%CE and \%VFE on PC, demonstrating a favorable overall trade-off across the three evaluation metrics.

\subsection{ Analytical Structure Awareness by our SCDM }
\label{sta}
Our SCDM achieves structure awareness by lifting the original dimension of the observed data, then learning a compressed structure. We analyze the stability of the lifted dimension and the learned subspaces as follows. In addition, a more detailed ablation study of the key components of SCDM is provided in Appendix~\ref{alofscdm}.

\subsubsection{Stability of the Lifted Dimension}
\label{lift}

\begin{table}[t]
\centering
\caption{
Stability of generation under different lifted dimensions $D$ on the single linear oscillator (LA) dataset.
The subspace dimension is fixed to $u=6$.
Results are reported as mean $\pm$ std over thirty random seeds.
}
\begin{tabular}{c c c c}
\hline
\(D\) & RMAE ($\times 10^{-2}$) & MDN \%CE & \%VFE \\
\hline
8  & \(1115.23 \pm 2995.80\) & \(1063.86 \pm 2873.34\) & \(+910747.44 \pm 2738803.69\) \\
12  & \(1353.74 \pm 7275.46\) & \(1335.20 \pm 7274.35\) & \(+76547446.03 \pm 419267640.61\) \\
16  & \(25.29 \pm 0.70\) & \(6.12 \pm 3.21\) & \(-1.02 \pm 2.18\) \\
32  & \(25.27 \pm 0.71\) & \(6.36 \pm 3.44\) & \(+0.64 \pm 1.73\) \\
64  & \(25.22 \pm 0.69\) & \(6.72 \pm 3.42\) & \(+1.36 \pm 1.17\) \\
128 & \(25.15 \pm 0.64\) & \(6.13 \pm 3.45\) & \(+1.35 \pm 1.09\) \\
\hline
\end{tabular}
\label{tab:random_lift_robustness}
\end{table}

As shown in Table~\ref{tab:random_lift_robustness}, increasing the number of the lifted dimensions generally improves the generation performance. This observation is consistent with the purpose of the lifting operation, i.e. the lifting operation projects the samples to a redundant feature space, which provides more combinations of the original features. As the number of the lifted dimensions increases, there is higher probability to come up with more helpful combined features that is aligned with the nature of the tasks. The experimental results are presented in the Appendix~\ref{app:lift_full_results}. We tested each experimental setting with $30$ random seeds and verified our assumption.

\begin{figure*}[t]
    \centering
    \begin{subfigure}[b]{0.28\textwidth}
        \centering
        \includegraphics[width=\textwidth,trim=0 1.2cm 0 0,clip]{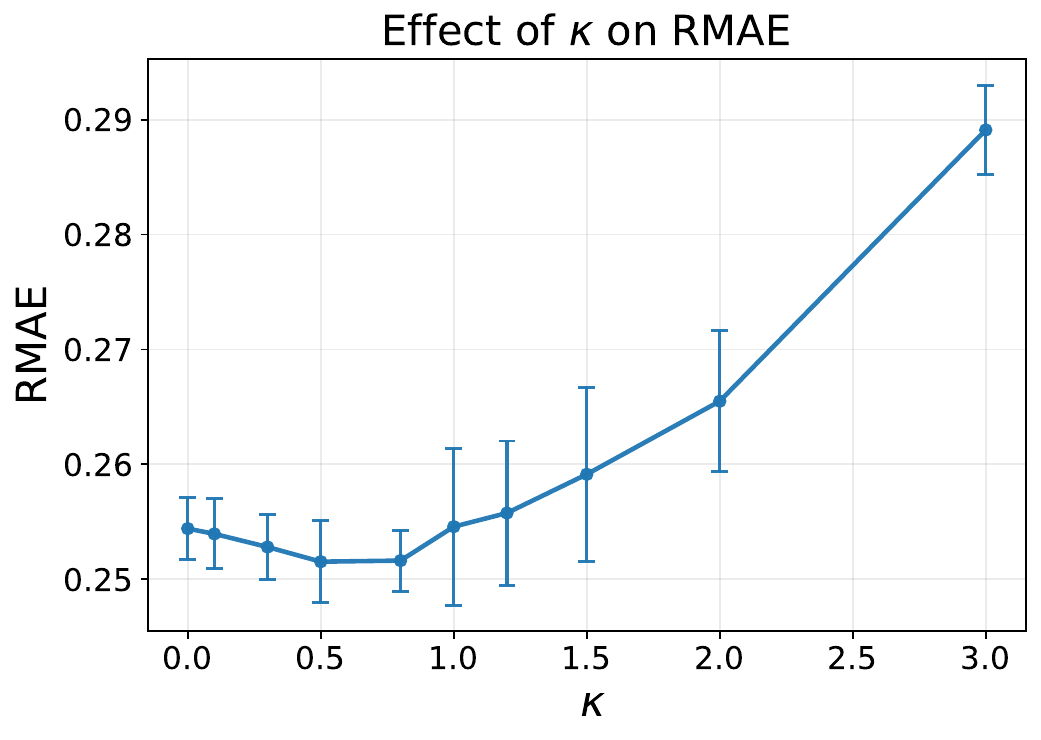}
        \label{fig:rla_kappa_rmae}
    \end{subfigure}
    \hspace{0.02\textwidth}
    \begin{subfigure}[b]{0.28\textwidth}
        \centering
        \includegraphics[width=\textwidth,trim=0 1.2cm 0 0,clip]{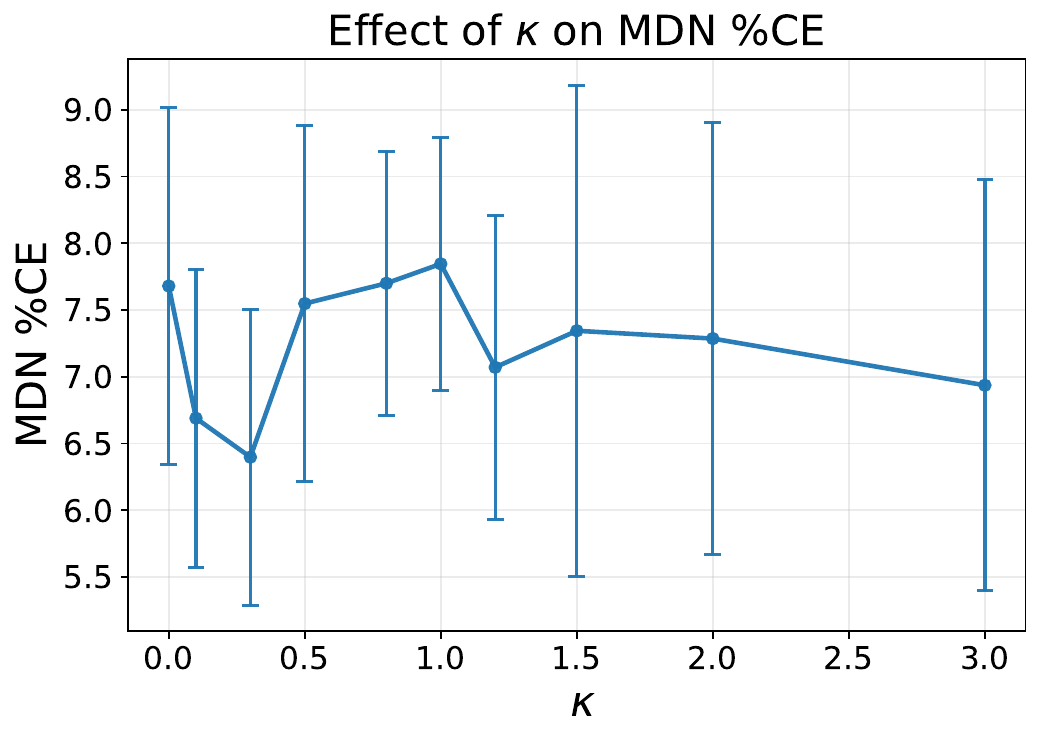}
        \label{fig:rla_kappa_mdnce}
    \end{subfigure}
    \hspace{0.02\textwidth}
    \begin{subfigure}[b]{0.28\textwidth}
        \centering
        \includegraphics[width=\textwidth,trim=0 1.2cm 0 0,clip]{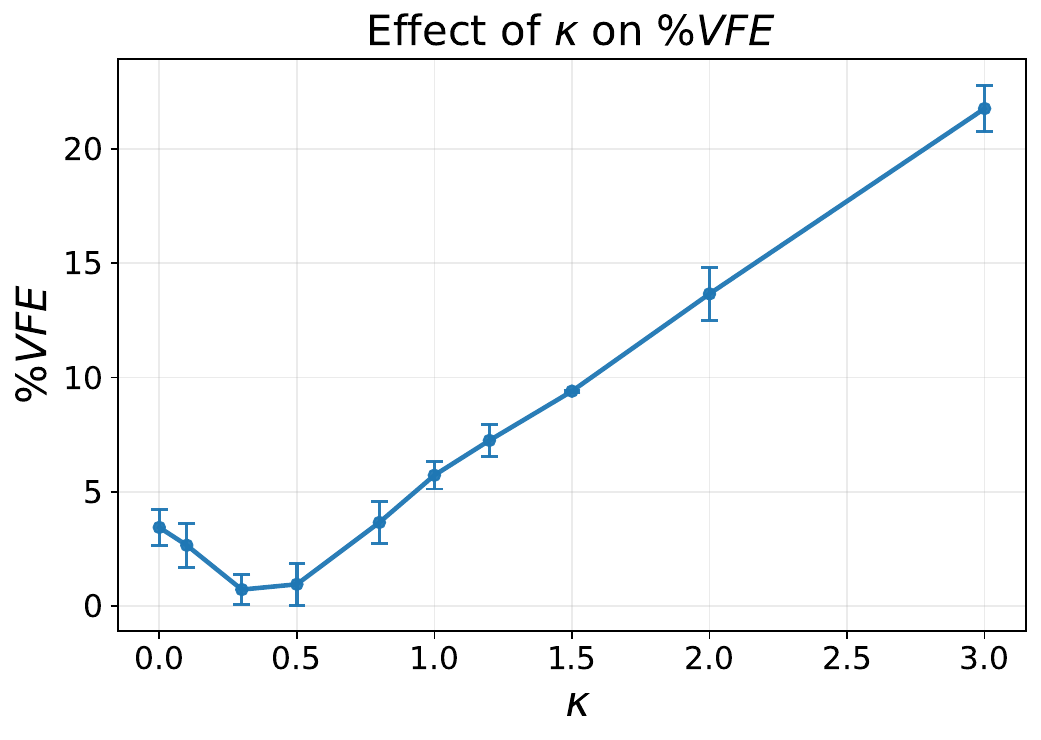}
        \label{fig:rla_kappa_vfe}
    \end{subfigure}
    \caption{
    Effect of the compression step size $\kappa$ on generation quality.
    The blue curve denotes the mean across random seeds, and the error bars indicate one standard deviation.
    }
    \label{fig:rla_kappa_sensitivity}
\end{figure*}

\subsubsection{Sensitivity to Compression Step Size and Subspace Dimension}
As shown in \eqref{eq:xt_tilde_approx3}, the compression behavior is mainly controlled by the step size $\kappa$ and the subspace dimension $u$. $\kappa$ determines the update strength, while $u$ affects both the scaling factor $\frac{u}{n\epsilon^2}$ and the dimension of the projected representation $Z_t=U^\top \hat{x}_t\in\mathbb{R}^{u\times n}$. We use the single linear oscillator (LA) as the primary case, train each setting with five random seeds.

First, we investigate the influence of the compression learning rate $\kappa$. As shown in Fig.~\ref{fig:rla_kappa_sensitivity}, moderate compression ($\kappa=0.3$--$0.5$) provides the best overall trade-off across the three metrics. In contrast, excessive compression degrades generation quality, suggesting the loss of useful information.

\begin{figure*}[t]
    \centering
    \begin{subfigure}[b]{0.28\textwidth}
        \centering
        \includegraphics[width=\textwidth,trim=0 1.2cm 0 0,clip]
        {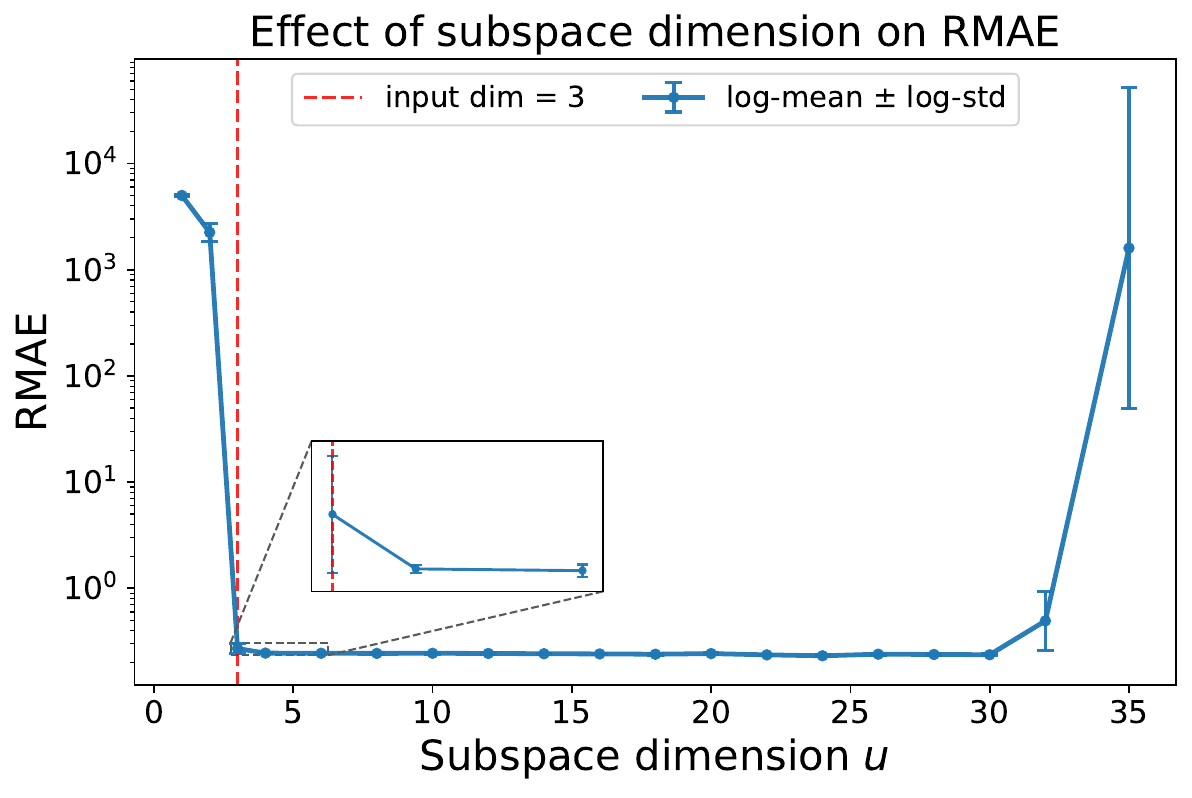}
        \label{fig:rla_rank_rmae}
    \end{subfigure}
    \hspace{0.02\textwidth}
    \begin{subfigure}[b]{0.28\textwidth}
        \centering
        \includegraphics[width=\textwidth,trim=0 1.2cm 0 0,clip]
        {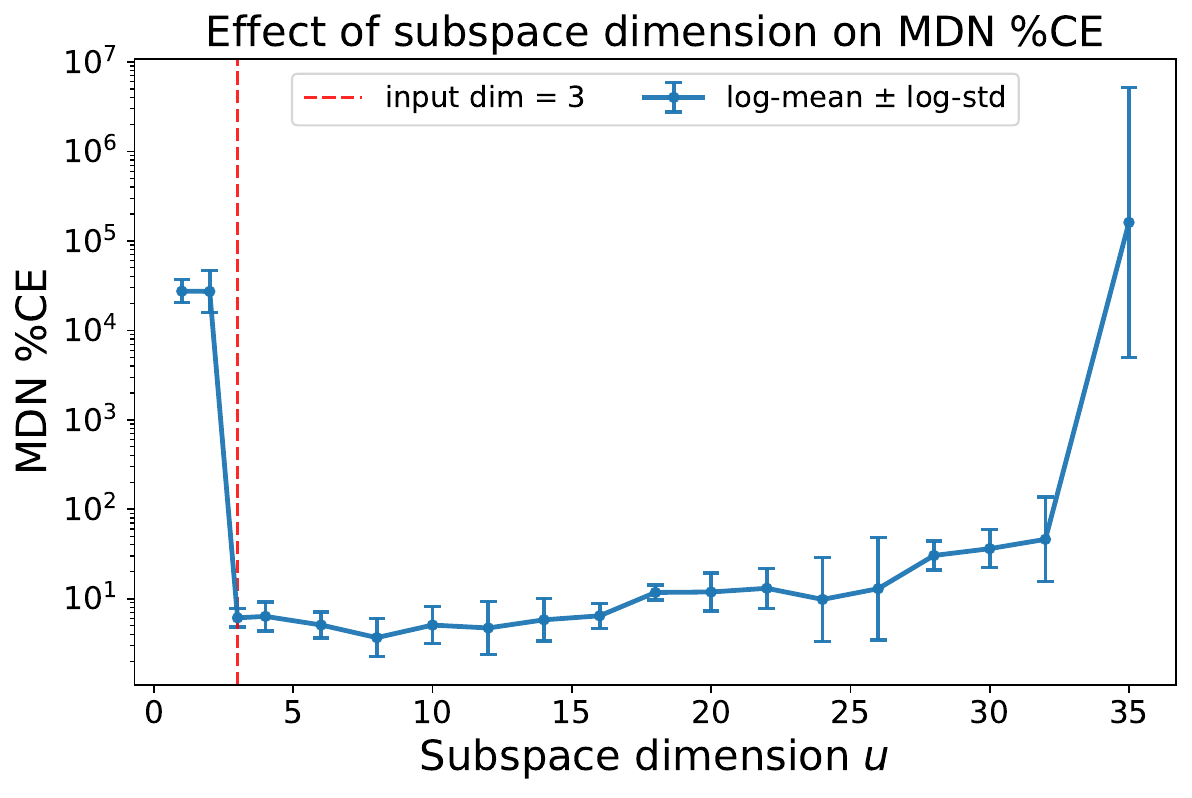}
        \label{fig:rla_rank_mdnce}
    \end{subfigure}
    \hspace{0.02\textwidth}
    \begin{subfigure}[b]{0.28\textwidth}
        \centering
        \includegraphics[width=\textwidth,trim=0 1.2cm 0 0,clip]
        {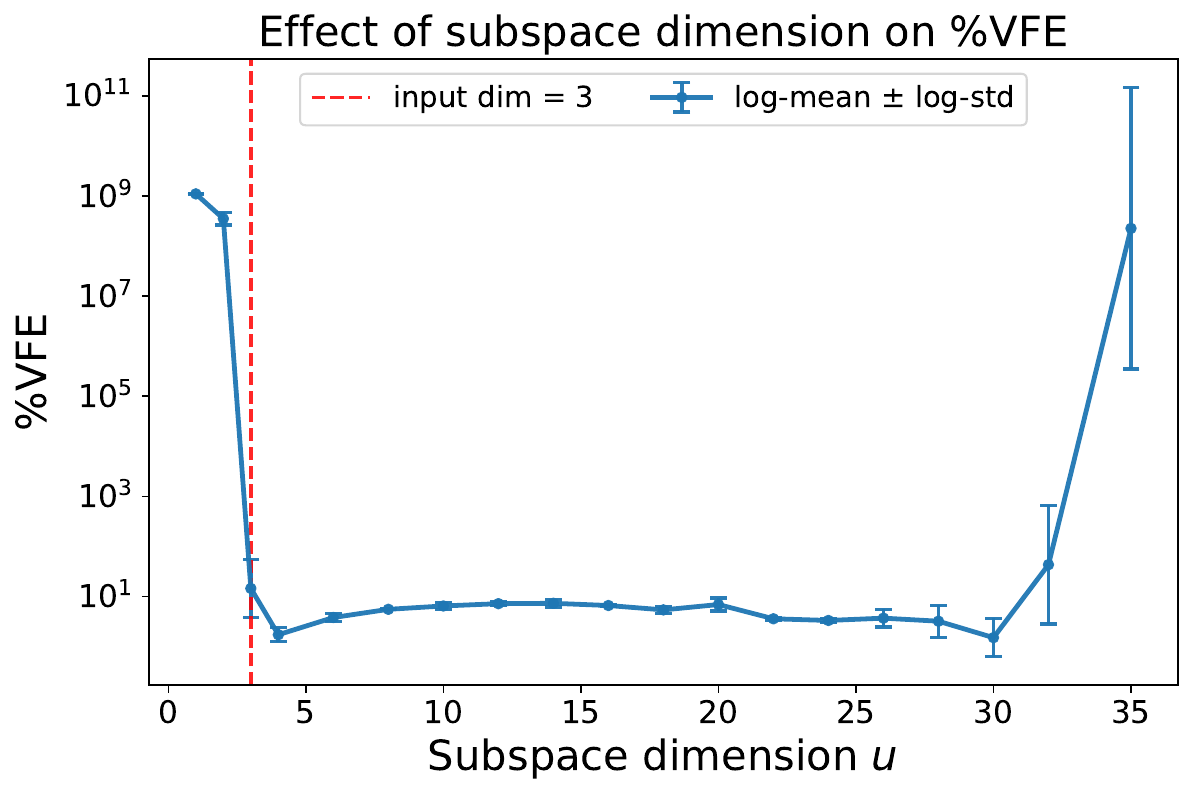}
        \label{fig:rla_rank_vfe}
    \end{subfigure}
    \caption{
    Effect of the subspace dimension $u$ on generation quality.
    The blue curve denotes the geometric mean across random seeds, and the
    error bars indicate one standard deviation in logarithmic space.
    The red dashed line marks the input state dimension.
    }
    \label{fig:rla_rank_sensitivity}
\end{figure*}

%Then, we investigate the influence of the subspace dimension $u$. As shown in Figure~\ref{fig:rla_rank_sensitivity}, the generation quality on LA is strongly affected by the choice of $u$. When $u$ is smaller than the input dimension, the subspace cannot fully cover the effective state variables, leading to degraded performance. Performance improves once $u$ reaches the input dimension, but overly large $u$ weakens the structural constraint and eventually harms generation quality. A similar trend is also observed on the other physical datasets, and the corresponding results are provided in Appendix~\ref{rank}.

Then, we investigate the influence of the subspace dimension $u$ on LA.
Figure~\ref{fig:rla_rank_sensitivity} shows that moderate values of $u$ achieve the best trade-off between representation capacity and structural constraint.
A similar trend is observed on the other physical datasets, with results provided in Appendix~\ref{rank}.

%这里还是

\subsubsection{Subspace Structural Analysis}

\begin{figure*}[t]
    \centering
    \includegraphics[
        width=0.98\textwidth,
        trim=3cm 19.3cm 3cm 2.6cm,
        clip
    ]{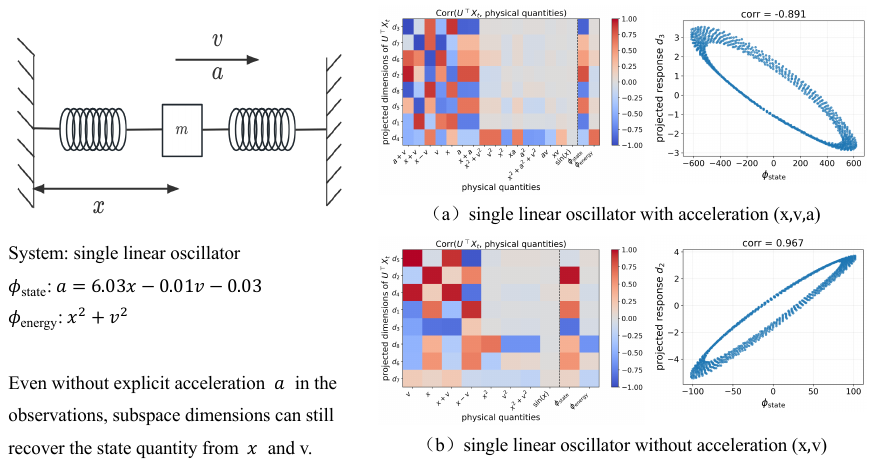}
    \caption{Interpretability analysis of dimensions in learned low-dimensional subspace for physical system: the single linear oscillator (LA). 
    In each panel, the left part shows the system schematic, the middle part reports the correlation heatmap between dimensions in learned subspace  and candidate physical targets, including state equation $\phi_{\mathrm{state}}$ and energy equation $\phi_{\mathrm{energy}}$. The right part visualizes the representative relation between a selected dimension and state equation.}
    \label{fig:three_systems_corr}
\end{figure*}

We further investigate the interpretability of dimensions in learned low-dimensional subspace under the linear oscillator (LA). For each dimension, we use its mean response as a scalar summary, so that it can be directly compared with scalar physical variables or formula-based targets. As an additional example, the corresponding interpretability analysis on PA is provided in Appendix~\ref{app:pa_interpretability}.

Since acceleration is determined by the underlying state equation, we compare settings with and without acceleration to test whether the learned representation can recover latent physical structure from the remaining state variables. As shown in Figure~\ref{fig:three_systems_corr}, even when acceleration $a$ is not included in the observations, several dimensions in the learned subspace still show strong correlations with raw variables and physically meaningful formula targets. This indicates that the learned subspace representation captures physical structure at a concept level, rather than merely reflecting individual variable responses.

%For LA $(x, v, a)$, the identified state-related quantity is $a^{\mathrm{LA}}(\mathbf{x}) = -6.035139\,x - 0.011593\,v - 0.030688$, and the identified energy-related quantity is $E^{\mathrm{LA}}(\mathbf{x}) = x^2 + v^2$. The fitted state equations show near-perfect agreement with the corresponding motion relations in the original data. Comparing the two settings allows us to examine whether the learned representation can recover the latent structure implied by the state variables.

%In particular, the correlation heatmaps reveal that multiple dimensions in the subspace remain clearly aligned with the acceleration. The representative scatter plots further support this finding by showing visible relations between dimension responses and the corresponding target quantities.

\subsection{ Robustness of Our SCDM }
\textbf{Datasets} To evaluate the robustness of SCDM under noisy training data and to investigate the generalization to image generation tasks, we conduct experiments on CIFAR-10. We construct multiple corrupted training sets by randomly selecting a certain proportion of training images (Noise = 0\%, 30\%, 40\%, 50\%) and adding zero-mean Gaussian noise with standard deviation $\sigma=0.1$ in pixel space, followed by clipping to [0,1]. The Inception Score and FID \citep{heusel2017gans} are computed with clean image set.

\textbf{Baselines.} \textbf{DDPM}~\citep{ho2020denoisingdiffusionprobabilisticmodels}. \textbf{SC-VAE}~\citep{xiao2024scvaesparsecodingbasedvariational} is a variational auto-encoder with LISTA-style sparse encoders. \textbf{Denoising Diffusion GAN}~\citep{xiao2022tacklinggenerativelearningtrilemma} combines the iterative denoising mechanism of diffusion models with adversarial training.

For image data, following CRATE~\citep{yu2023whiteboxtransformerssparserate}, we reshape the U-Net bottleneck features as $X_t\in\mathbb{R}^{D\times n}$, where $D$ and $n$ denote the channel and spatial dimensions, respectively.
SCDM is then applied to this matrix, with subspace projection along the channel dimension and similarity interaction among spatial positions.  For CIFAR-10, the $256\times4\times4$ U-Net bottleneck feature map is reshaped to $X_t\in\mathbb{R}^{256\times16}$, lifted to $\phi(X_t)\in\mathbb{R}^{512\times16}$, and projected by $U\in\mathbb{R}^{512\times32}$ to $Z_t\in\mathbb{R}^{32\times16}$. We use one compression update using $\epsilon=3.0$ and $\kappa=0.5$.

\begin{table}
\centering
\caption{FID and IS on CIFAR-10 under different levels of noisy training data. The last column reports the FID degradation relative to the clean-training setting (0\% noise) for each model.}
\label{tab:cifar_noisy_main}
\begin{tabular}{c l c c c}
\hline
\textbf{Noise (\%)} & \textbf{Model} & \textbf{FID} $\downarrow$ & \textbf{IS} $\uparrow$ & \textbf{FID Degradation} $\downarrow$ \\
\hline
0   & SCDM  & \textbf{2.86}   & \textbf{9.95 $\pm$ 0.13} & - \\
0   & DDPM  & 3.17   & 9.46 $\pm$ 0.11 & - \\
0   & SC-VAE & 4.41 & 6.22 $\pm$ 0.08 & - \\
0   & Denoising Diffusion GAN & 3.75 & 9.63 $\pm$ 0.11 & - \\
\hline
30  & SCDM & \textbf{22.75} & \textbf{9.17 $\pm$ 0.14} & \textbf{19.89} \\
30  & DDPM & 30.55 & 8.77 $\pm$ 0.08 & 27.38 \\
30  & SC-VAE & 45.93 & 5.99 $\pm$ 0.07 & 41.52 \\
30  & Denoising Diffusion GAN & 25.56 & 8.71 $\pm$ 0.14 & 21.81 \\
\hline
40  & SCDM & \textbf{32.96} & \textbf{8.49 $\pm$ 0.16} & \textbf{30.10} \\
40  & DDPM & 43.90 & 8.15 $\pm$ 0.13 & 40.73 \\
40  & SC-VAE & 49.01 & 5.79 $\pm$ 0.10 & 44.60 \\
40  & Denoising Diffusion GAN & 38.56 & 8.19 $\pm$ 0.12 & 34.81 \\
\hline
50  & SCDM & \textbf{51.16} & \textbf{7.81 $\pm$ 0.09} & \textbf{48.30} \\
50  & DDPM & 59.67 & 7.44 $\pm$ 0.11 & 56.50 \\
50  & SC-VAE & 53.11 & 5.76 $\pm$ 0.08 & 48.70 \\
50  & Denoising Diffusion GAN & 57.37 & 6.51 $\pm$ 0.09 & 53.62 \\
\hline
\end{tabular}
\end{table}

The results are summarized in Table~\ref{tab:cifar_noisy_main}. As the corruption level increases, the performance of all methods degrades; however, SCDM exhibits consistently smaller degradation and maintains a clearer advantage over the baselines under noisy training conditions. Visual examples of generated samples under different noise levels are provided in Appendix~\ref{ci}.

\section{Conclusion}
In this paper, we propose the SCDM, a novel framework that integrates structured representation learning into diffusion models to learn the meaningful low-dimensional structures in the reverse diffusion process. The implicitly learned structure-aware representations improves the generation quality and better aligns with underlying intrinsic laws in some typical physics experiments. Empirical results on CIFAR-10 and several physical datasets demonstrate that the structure-aware compression mechanism is a promising direction to research on.

\subsection*{AI use statement}

Generative AI tools were used solely for language editing and improving the readability of the manuscript, without affecting the core methodology, scientific rigor, or originality of the research. This research does not involve LLMs as any core, original, or nonstandard component. The authors take full responsibility for the final content of this work.

\subsection*{Reproducibility statement}

Detailed experimental settings and implementation details are provided within each experimental section, covering both the main experiments and ablation studies. In addition, executable code is provided in the supplementary materials to further facilitate reproduction of the reported results.

\bibliography{iclr2027_conference}
\bibliographystyle{iclr2027_conference}

\appendix
\section{Appendix}

\section{Theoretical Analysis, Training, and Sampling of SCDM}

In this section, we provide a theoretical analysis of Structure-aware Compression Diffusion Models (SCDM). Specifically, we derive the SCDM training objective from the evidence lower bound (ELBO), elucidating the relationship between structure-aware compression and posterior approximation. We further explain how the derived objective is optimized during training and how SCDM performs sampling during inference.

\subsection{Theoretical Derivation of SCDM}

Following the standard DDPM formulation, the evidence
lower bound (ELBO) can be expressed as
\begin{equation}
\begin{aligned}
\mathrm{ELBO}_{\theta}(x_0)
=&\;
\mathbb{E}_{q(x_1|x_0)}
\left[\log p_{\theta}(x_0|x_1)\right]
\\
&-
D_{\mathrm{KL}}
\left(
q(x_T|x_0)\|p(x_T)
\right)
\\
&-
\sum_{t=2}^{T}
\mathbb{E}_{q(x_t|x_0)}
\left[
\frac{1}{2\sigma_q^2(t)}
\left\|
\mu_q(x_t,x_0)-\mu_{\theta}(x_t,t)
\right\|_2^2
\right].
\end{aligned}
\label{eq:scdm_elbo_initial}
\end{equation}

Here, the standard DDPM forward process is defined by
\begin{equation}
q(x_t|x_{t-1})
=
\mathcal{N}
\left(
x_t;
\sqrt{\alpha_t}x_{t-1},
\beta_t I
\right),
\end{equation}
where
\begin{equation}
\alpha_t=1-\beta_t,
\qquad
\bar{\alpha}_t=\prod_{s=1}^{t}\alpha_s.
\end{equation}

The corresponding forward marginal distribution is
\begin{equation}
q(x_t|x_0)
=
\mathcal{N}
\left(
x_t;
\sqrt{\bar{\alpha}_t}x_0,
(1-\bar{\alpha}_t)I
\right).
\label{eq:forward_marginal}
\end{equation}

The forward posterior is given by
\begin{equation}
q(x_{t-1}|x_t,x_0)
=
\mathcal{N}
\left(
x_{t-1};
\mu_q(x_t,x_0),
\sigma_q^2(t)I
\right),
\label{eq:true_posterior}
\end{equation}
where, for $t\geq 2$,
\begin{equation}
\begin{aligned}
\mu_q(x_t,x_0)
=&\;
\frac{
\sqrt{\alpha_t}(1-\bar{\alpha}_{t-1})
}{
1-\bar{\alpha}_t
}x_t
+
\frac{
\beta_t\sqrt{\bar{\alpha}_{t-1}}
}{
1-\bar{\alpha}_t
}x_0,
\end{aligned}
\label{eq:posterior_mean}
\end{equation}
and
\begin{equation}
\sigma_q^2(t)
=
\frac{
1-\bar{\alpha}_{t-1}
}{
1-\bar{\alpha}_t
}\beta_t.
\label{eq:posterior_variance}
\end{equation}

Since the forward noise schedule is fixed,
both $\mu_q(x_t,x_0)$ and $\sigma_q^2(t)$
are analytically determined.
Consequently, the forward posterior does not
contain learnable parameters. Furthermore, the prior $p(x_T)=\mathcal{N}(0,I)$
is fixed. Thus,
\begin{equation}
\nabla_\theta
D_{\mathrm{KL}}
\left(
q(x_T|x_0)\|p(x_T)
\right)
=0.
\end{equation}

Therefore, maximizing the ELBO requires optimizing
the reconstruction term and reducing the posterior
approximation error associated with the learned
reverse distribution.

In particular, assuming matched fixed Gaussian
variances, the posterior KL divergence satisfies
\begin{equation}
\begin{aligned}
&D_{\mathrm{KL}}
\left(
q(x_{t-1}|x_t,x_0)
\|
p_\theta(x_{t-1}|x_t)
\right)
\\
&=
D_{\mathrm{KL}}
\left(
\mathcal{N}(\mu_q,\sigma_q^2(t)I)
\|
\mathcal{N}(\mu_\theta,\sigma_q^2(t)I)
\right)
\\
&=
\frac{1}{2\sigma_q^2(t)}
\left\|
\mu_q(x_t,x_0)-\mu_\theta(x_t,t)
\right\|_2^2.
\end{aligned}
\label{eq:gaussian_kl}
\end{equation}

Hence, posterior approximation is directly related to the accuracy of the learned reverse mean. The reverse mean of a noise-prediction-based DDPM is parameterized as
\begin{equation}
\mu_\theta(x_t,t)
=
\frac{1}{\sqrt{\alpha_t}}
\left(
x_t-
\frac{\beta_t}{\sqrt{1-\bar{\alpha}_t}}
\epsilon_\theta(x_t,t)
\right).
\label{eq:ddpm_reverse_mean}
\end{equation}

The forward diffusion process can equivalently be written as
\begin{equation}
x_t
=
\sqrt{\bar{\alpha}_t}x_0
+
\sqrt{1-\bar{\alpha}_t}\epsilon,
\qquad
\epsilon\sim\mathcal{N}(0,I).
\label{eq:forward_noise}
\end{equation}
Substituting Eq.~\eqref{eq:forward_noise}
into Eq.~\eqref{eq:posterior_mean} gives
\begin{equation}
\mu_q(x_t,x_0)
=
\frac{1}{\sqrt{\alpha_t}}
\left(
x_t-
\frac{\beta_t}{\sqrt{1-\bar{\alpha}_t}}
\epsilon
\right).
\label{eq:true_mean_noise}
\end{equation}
Under the squared-error objective, the optimal
noise estimator is the conditional expectation
\begin{equation}
\epsilon^*(x_t,t)
=
\mathbb{E}[\epsilon|x_t].
\label{eq:optimal_noise}
\end{equation}
Accordingly, the optimal reverse mean within
the fixed-variance Gaussian family is
\begin{equation}
\mu^*(x_t,t)
=
\frac{1}{\sqrt{\alpha_t}}
\left(
x_t-
\frac{\beta_t}{\sqrt{1-\bar{\alpha}_t}}
\mathbb{E}[\epsilon|x_t]
\right).
\label{eq:optimal_reverse_mean}
\end{equation}
Moreover, since
\begin{equation}
\epsilon
=
\frac{
x_t-\sqrt{\bar{\alpha}_t}x_0
}{
\sqrt{1-\bar{\alpha}_t}
},
\end{equation}
we have
\begin{equation}
\mathbb{E}[\epsilon|x_t]
=
\frac{1}{\sqrt{1-\bar{\alpha}_t}}
\left(
x_t-
\sqrt{\bar{\alpha}_t}
\mathbb{E}[x_0|x_t]
\right).
\label{eq:conditional_noise_mean}
\end{equation}

Equations~\eqref{eq:optimal_reverse_mean} and~\eqref{eq:conditional_noise_mean} show that optimal reverse-mean estimation depends on the information in $x_t$ that determines the conditional expectation $\mathbb{E}[\epsilon|x_t]$. This observation motivates us to investigate whether denoising-relevant information can be represented in a compact structural form. Specifically, for a deterministic representation
$Z_t=F(x_t)$, if
\begin{equation}
\mathbb{E}[\epsilon|Z_t]
=
\mathbb{E}[\epsilon|x_t],
\label{eq:mean_sufficiency}
\end{equation}
then $Z_t$ preserves the information necessary for optimal noise prediction.

In many physical systems, observations exhibit low-dimensional structural regularities arising from underlying physical laws and constraints. Similarly, image data often contain substantial spatial correlations and structural redundancy. Motivated by these observations, we introduce a structure-aware representation learning mechanism to facilitate denoising while encouraging compact representations.

As detailed in the main text, SCDM introduces a structure-aware compression module to extract denoising-relevant representations from noisy observations. Specifically, the noisy input $x_t$ is first lifted into a higher-dimensional feature space through $M_\psi$ and then projected onto a learned low-dimensional subspace $U$. The resulting representation $Z_t=U^\top M_\psi(x_t)$ is further refined by coding-rate compression, as formulated in Eq.~\eqref{eq:xt_tilde_approx3}.

The overall structure-aware representation can therefore be expressed as
\begin{equation}
\tilde{Z}_t
=
C_\kappa\left(U^\top M_\psi(x_t)\right),
\label{eq:scdm_representation}
\end{equation}
where $C_\kappa$ denotes the coding-rate compression operator. This transformation introduces a structural inductive bias into the denoising process, encouraging the learned representation to capture information relevant to noise prediction.

We now derive the variational objective associated with the SCDM parameterization. The forward diffusion process remains
identical to that of DDPM. The reverse transition is modeled as
\begin{equation}
p_{\theta,\psi,U}(x_{t-1}|x_t)
=
\mathcal{N}
\left(
x_{t-1};
\mu_{\theta}(x_t,t),
\sigma_t^2 I
\right),
\label{eq:scdm_reverse_distribution}
\end{equation}
where
\begin{equation}
\mu_{\theta}(x_t,t)
=
\frac{1}{\sqrt{\alpha_t}}
\left(
x_t-
\frac{\beta_t}{\sqrt{1-\bar{\alpha}_t}}
g_\theta(\tilde{Z}_t,t)
\right).
\label{eq:scdm_reverse_mean}
\end{equation}

Here, $g_\theta$ denotes the denoising network. By substituting the learned representation
from Eq.~\eqref{eq:scdm_representation},
we obtain
\begin{equation}
\begin{aligned}
\mu_{\theta}(x_t,t)
=
\frac{1}{\sqrt{\alpha_t}}
\Bigg(
x_t-
\frac{\beta_t}{\sqrt{1-\bar{\alpha}_t}}
g_\theta
\left(
C_\kappa
\left(
U^\top M_\psi(x_t)
\right),t
\right)
\Bigg).
\end{aligned}
\label{eq:scdm_reverse_mean_expanded}
\end{equation}

Comparing
Eq.~\eqref{eq:true_mean_noise}
with
Eq.~\eqref{eq:scdm_reverse_mean},
we obtain
\begin{equation}
\begin{aligned}
&\mu_q(x_t,x_0)
-\mu_{\theta}(x_t,t)
=
\frac{\beta_t}
{\sqrt{\alpha_t(1-\bar{\alpha}_t)}}
\left(
g_\theta(\tilde{Z}_t,t)-\epsilon
\right).
\end{aligned}
\label{eq:scdm_mean_difference}
\end{equation}

For $t\geq2$, assuming
$\sigma_t^2=\sigma_q^2(t)$,
the Gaussian KL divergence becomes
\begin{equation}
\begin{aligned}
&D_{\mathrm{KL}}
\left(
q(x_{t-1}|x_t,x_0)
\|
p_{\theta,\psi,U}(x_{t-1}|x_t)
\right)
\\
&=
\frac{1}{2\sigma_q^2(t)}
\left\|
\mu_q-\mu_{\theta}
\right\|_2^2
\\
&=
\frac{\beta_t^2}
{2\sigma_q^2(t)\alpha_t
(1-\bar{\alpha}_t)}
\left\|
\epsilon-g_\theta(\tilde{Z}_t,t)
\right\|_2^2.
\end{aligned}
\label{eq:scdm_kl}
\end{equation}

Consequently, the SCDM ELBO can be written as
\begin{equation}
\begin{aligned}
\mathrm{ELBO}_{\theta,\psi,U}(x_0) =\;
&\mathbb{E}_{q(x_1|x_0)}
\left[
\log p_{\theta,\psi,U}(x_0|x_1)
\right]-
D_{\mathrm{KL}}
\left(
q(x_T|x_0)\|p(x_T)
\right)
\\
&-
\sum_{t=2}^{T}
w_t
\mathbb{E}_{q(x_t|x_0)}
\left[
\left\|
\epsilon-g_\theta(\tilde{Z}_t,t)
\right\|_2^2
\right],
\end{aligned}
\label{eq:scdm_elbo}
\end{equation}
where
\begin{equation}
w_t=
\frac{\beta_t^2}
{2\sigma_q^2(t)\alpha_t
(1-\bar{\alpha}_t)}.
\label{eq:scdm_weight}
\end{equation}

For $t=1$, we assume a fixed positive reconstruction
variance $\sigma_1^2>0$. The reconstruction term becomes
\begin{equation}
\begin{aligned}
&\log p_{\theta,\psi,U}(x_0|x_1)\\
&\propto
-\frac{1}{2\sigma_1^2}
\left\|\mu_{\mathrm{SCDM}}(x_1,1)-x_0\right\|_2^2\\
&=
-\frac{\beta_1^2}
{2\sigma_1^2\alpha_1(1-\bar{\alpha}_1)}
\left\|\epsilon-g_\theta(\tilde Z_1,1)\right\|_2^2\\
&=
-w_1\left\|\epsilon-g_\theta(\tilde Z_1,1)\right\|_2^2.
\end{aligned}
\label{eq:scdm_reconstruction}
\end{equation}

The prior-matching term is independent of the learnable parameters and can therefore be omitted when optimizing the ELBO. Therefore, under these fixed-variance Gaussian assumptions, maximizing the ELBO with respect to $\theta,\psi,U$ is equivalent to minimizing the weighted objective
\begin{equation}
\begin{aligned}
\mathcal{L}
=
\sum_{t=1}^{T}
w_t
\mathbb{E}_{x_0,\epsilon}
\left[
\left\|
\epsilon-
g_\theta
\left(
C_\kappa
\left(
U^\top M_\psi(x_t)
\right),t
\right)
\right\|_2^2
\right].
\end{aligned}
\label{eq:scdm_vlb_loss}
\end{equation}

This derivation establishes the connection between structure-aware compression and the DDPM variational objective.

\subsection{Training and Sampling Procedures}

Following the simplified DDPM training objective, we omit the timestep-dependent weight $w_t$ and optimize
\begin{equation}
\begin{aligned}
(\theta^*,\psi^*,U^*)
=
\arg\min_{\theta,\psi,U}
\mathbb{E}_{x_0,t,\epsilon}
\Bigg[
\Big\|
\epsilon-
g_\theta
\left(
C_\kappa
\left(
U^\top M_\psi(x_t)
\right),t
\right)
\Big\|_2^2
\Bigg].
\end{aligned}
\label{eq:scdm_training_objective}
\end{equation}

The denoising network, lifting network,
and subspace basis are jointly updated
using gradient-based optimization:
\begin{equation}
\begin{aligned}
\theta
&\leftarrow
\theta-\eta_\theta\nabla_\theta\mathcal{L},
\\
\psi
&\leftarrow
\psi-\eta_\psi\nabla_\psi\mathcal{L},
\\
U
&\leftarrow
U-\eta_U\nabla_U\mathcal{L}.
\end{aligned}
\label{eq:scdm_gradient_updates}
\end{equation}

The compression operator~\ref{eq:xt_tilde_approx3} involves a softmax-based similarity computation over the representation matrix. For image datasets, the similarity operation captures relationships among spatial features within each image. For physical datasets, the similarity operation can exploit relationships among representation vectors constructed from multiple samples within a mini-batch. A sufficiently large mini-batch may provide more diverse samples for estimating these relationships.

During inference, new samples are generated by initializing
\begin{equation}
x_T\sim\mathcal{N}(0,I).
\label{eq:scdm_initial_noise}
\end{equation}

At each reverse timestep $t$, the
structure-aware representation is
constructed as
\begin{equation}
\tilde{Z}_t
=
C_\kappa
\left(
U^\top M_\psi(x_t)
\right).
\label{eq:scdm_sampling_representation}
\end{equation}

The reverse mean is evaluated using
the trained denoising network:
\begin{equation}
\begin{aligned}
\mu_{\theta}(x_t,t)
=
\frac{1}{\sqrt{\alpha_t}}
\left(
x_t-
\frac{\beta_t}{\sqrt{1-\bar{\alpha}_t}}
g_\theta(\tilde{Z}_t,t)
\right).
\end{aligned}
\label{eq:scdm_sampling_mean}
\end{equation}

The next sample is generated by
\begin{equation}
x_{t-1}
=
\mu_{\theta}(x_t,t)
+\sigma_t\gamma,
\label{eq:scdm_sampling_update}
\end{equation}
where
\begin{equation}
\gamma\sim\mathcal{N}(0,I)
\quad\text{for }t>1,
\qquad
\gamma=0
\quad\text{for }t=1.
\end{equation}

For image generation, the compression module operates on spatial feature representations within the denoising network. Thus, the spatial structure of an individual image can provide multiple representation vectors for the similarity operation.

For physical data generation, we can adopt two sampling strategies to construct a matrix of representations for structure-aware compression. The first is batch generation, where multiple noise vectors are independently sampled from a standard Gaussian distribution and jointly denoised. The second is sampling a single datum, where a single Gaussian noise vector is duplicated to construct a batch, followed by stochastic reverse diffusion with independently sampled noise at each step.

To verify the feasibility of the second strategy, we conducted additional experiments on the LA dataset. Across five random seeds, independent and duplicated Gaussian initialization achieved nearly identical results, with RMAE values of 25.1508 and 25.1526 ($\times 10^{-2}$), MDN \%CE values of 5.5474 and 5.5429, and \%VFE values of 3.8785 and 3.8828, respectively. These results demonstrate that duplicated initialization achieves comparable generation quality under the evaluated metrics.

\section{Computational Infrastructure for Experiments}
\label{A1}
Experiments ran on a single NVIDIA RTX A6000 (48 GB, Driver 535.230.02, CUDA 12.2) under Ubuntu 22.04. Code was executed in PyTorch 2.3.

\section{Limitation and Discussion}
\label{li}
In this paper, we propose the SCDM, a novel framework that integrates structured representation learning into diffusion models to learn the meaningful low-dimensional structures in the reverse diffusion process. Despite its effectiveness, SCDM introduces several hyperparameters, including the lifting dimension, subspace dimension, and compression step size, whose automatic or adaptive selection is left for future work.

\section{Sensitivity Analysis of Batch Size}

To further investigate the effect of $\operatorname{softmax}(Z_t^{T}Z_t)$, which models pairwise relationships among the $n$ samples within a batch, we conduct a sensitivity experiment on the batch size using the LA dataset. The lifted dimension is fixed to $D=64$ and the subspace dimension is fixed to $u=6$. Results are reported over ten random seeds. Stable ratio denotes the percentage of runs that produce valid generations without numerical collapse. For collapsed runs, the generation metrics exhibit abnormally large numerical values, which is consistent with the instability observed under small lifted dimensions in Appendix~\ref{app:lift_full_results}. Therefore, these runs are included only for computing the stable ratio and are not included in the reported metric statistics.

\begin{table}[H]
\centering
\caption{Sensitivity analysis of batch size. Results are reported over ten random seeds.}
\label{tab:batch_size_sensitivity}
\begin{tabular}{ccccc}
\toprule
\textbf{Batch Size} & 
\textbf{Stable Ratio} & 
\textbf{RMAE ($\times 10^{-2}$)} & 
\textbf{MDN \%CE} & 
\textbf{\%VFE} \\
\midrule
16  & 20\%  & $25.19 \pm 0.12$ & $7.20 \pm 0.72$ & $-1.38 \pm 1.00$ \\
32  & 50\%  & $25.03 \pm 0.30$ & $6.02 \pm 2.41$ & $+0.60 \pm 0.69$ \\
64  & 90\%  & $25.26 \pm 0.41$ & $5.42 \pm 2.49$ & $+0.90 \pm 0.92$ \\
128 & 100\% & $25.47 \pm 0.56$ & $7.39 \pm 2.61$ & $+2.46 \pm 0.57$ \\
256 & 100\% & $25.74 \pm 0.54$ & $7.47 \pm 3.02$ & $+3.10 \pm 1.15$ \\
\bottomrule
\end{tabular}
\end{table}

The results show that small batches can still achieve competitive generation metrics. However, their substantially lower stable ratios indicate a much higher probability of numerical collapse. Increasing the batch size mainly improves training stability and robustness.

\section{Ablation Study of SCDM}
\label{alofscdm}
To evaluate the contribution of each component in SCDM, we conduct an 
ablation study on the LA dataset, whose observations consist of displacement, velocity, and acceleration. As shown in Table~\ref{tab:scdm_ablation}, we systematically ablate the lifting and compression to examine their individual contributions, with particular emphasis on the importance of Lift \& Learn. The results show that these components provide complementary contributions, with the full SCDM achieving the best RMAE and \%VFE.

We further investigate the necessity of the lifting operation by comparing SCDM with and without lifting where the lifting dimension was fixed at $D=64$. Without lifting, the projected subspace dimension is naturally constrained to be no larger than the original feature dimension. As shown in Table~\ref{tab:scdm_ablation}, the experimental results are consistent with the observations in Figure~\ref{fig:rla_rank_sensitivity}. When $u$ is restricted to the original input dimension, the comparison with the no-lifting variant still shows the advantage introduced by the lifting operation. Increasing the subspace dimension to $u=6$ substantially improves the overall generation quality, demonstrating that lifting is important for providing a richer feature space.

\begin{table}[H]
\centering
\caption{Ablation study of the main components of SCDM on the LA dataset.
All results are reported as mean $\pm$ standard deviation over ten random seeds.}
\label{tab:scdm_ablation}
\begin{tabular}{lccc}
\toprule
\textbf{Method} &
\textbf{RMAE ($\times 10^{-2}$)$\downarrow$} &
\textbf{MDN \%CE$\downarrow$} &
\textbf{\%VFE$\downarrow$} \\
\midrule
DDPM
& $25.88 \pm 0.76$ & $4.51 \pm 2.90$ & $3.41 \pm 1.72$ \\

DDPM + Lifting
& $25.54 \pm 0.49$ & $7.84 \pm 3.24$ & $3.01 \pm 1.57$ \\

DDPM + Lifting + Projection
& $25.49 \pm 0.93$ & $6.88 \pm 3.68$ & $3.58 \pm 0.80$ \\

SCDM No Lifting ($u=3$)
& $25.83 \pm 0.54$ & $7.13 \pm 2.54$ & $3.78 \pm 1.02$ \\

Full SCDM ($u=3$)
& $25.77 \pm 0.44$ & $7.08 \pm 3.17$ & $3.85 \pm 1.43$ \\

Full SCDM ($u=6$)
& $25.31 \pm 0.90$ & $6.70 \pm 3.73$ & $2.60 \pm 0.53$ \\
\bottomrule
\end{tabular}
\end{table}

Furthermore, we investigate the importance of lifting on CIFAR-10. For a fair comparison, the no-lifting variant directly projects the 256-dimensional U-Net bottleneck features, whereas the full SCDM first lifts them to 512 dimensions; both use the same subspace dimension $u=32$. As shown in Table~\ref{tab:cifar_lifting_ablation}, the full SCDM achieves better FID and IS, further demonstrating the benefit of lifting for image generation.

\begin{table}[t]
\centering
\caption{Ablation study of the lifting operation on CIFAR-10.}
\label{tab:cifar_lifting_ablation}
\begin{tabular}{lcc}
\toprule
\textbf{Method} & \textbf{FID}$\downarrow$ & \textbf{IS}$\uparrow$ \\
\midrule
DDPM & 3.17 & $9.46 \pm 0.11$ \\
SCDM No Lifting & 3.14 & $9.46 \pm 0.10$ \\
Full SCDM & 2.86& $9.95 \pm 0.13$ \\
\bottomrule
\end{tabular}
\end{table}

\section{Computational Efficiency Analysis}
\label{app:computational_efficiency}

To evaluate the additional computational overhead introduced by SCDM, we compare the computational efficiency of DDPM, DDPM with only the lifting operation, and the full SCDM on the single linear oscillator (LA) dataset. The experiments are conducted on a single NVIDIA A800 GPU with a batch size of 128. We report the number of parameters, training and sampling throughput, and peak GPU memory consumption.

\begin{table}[H]
\centering
\caption{Computational efficiency comparison on the LA dataset. Throughput is 
reported in samples per second and peak memory consumption in MiB.}
\label{tab:computational_efficiency}
\begin{tabular}{lccccc}
\toprule
\textbf{Method} &
\textbf{Params} &
\textbf{Train Thr.} &
\textbf{Sample Thr.} &
\textbf{Train Mem.} &
\textbf{Sample Mem.} \\
&
&
\textbf{(samples/s)} &
\textbf{(samples/s)} &
\textbf{(MiB)} &
\textbf{(MiB)} \\
\midrule
DDPM           & 1.126M & 46,957 & 377.3 & 46.36 & 22.63 \\
DDPM + Lifting & 1.193M & 35,868 & 325.6 & 48.15 & 22.95 \\
Full SCDM      & 1.134M & 23,723 & 292.6 & 46.57 & 22.70 \\
\bottomrule
\end{tabular}
\end{table}

As shown in Table~\ref{tab:computational_efficiency}, we acknowledge that the complete structure-aware operation introduces runtime overhead. Nevertheless, the absolute computational cost remains practically manageable for the relatively small physical datasets considered in this word: Full SCDM can still generate approximately 293 samples per second. We consider this overhead acceptable given the improved generation quality and the additional structurally interpretable representation provided bu SCDM.

\section{Real physical systems}
To further evaluate the generation performance of SCDM across different physical systems, we provide a qualitative comparison with DDPM by visualizing the first two dimensions of the generated samples on six physical datasets.

\begin{figure*}[t]
\centering
\setlength{\tabcolsep}{5pt}
\renewcommand{\arraystretch}{1.0}

\begin{tabular}{@{}ccc@{}}

% ===== First group: DL, LA, LH =====

\textbf{DL} & \textbf{LA} & \textbf{LH} \\[3pt]

\includegraphics[width=0.31\textwidth]{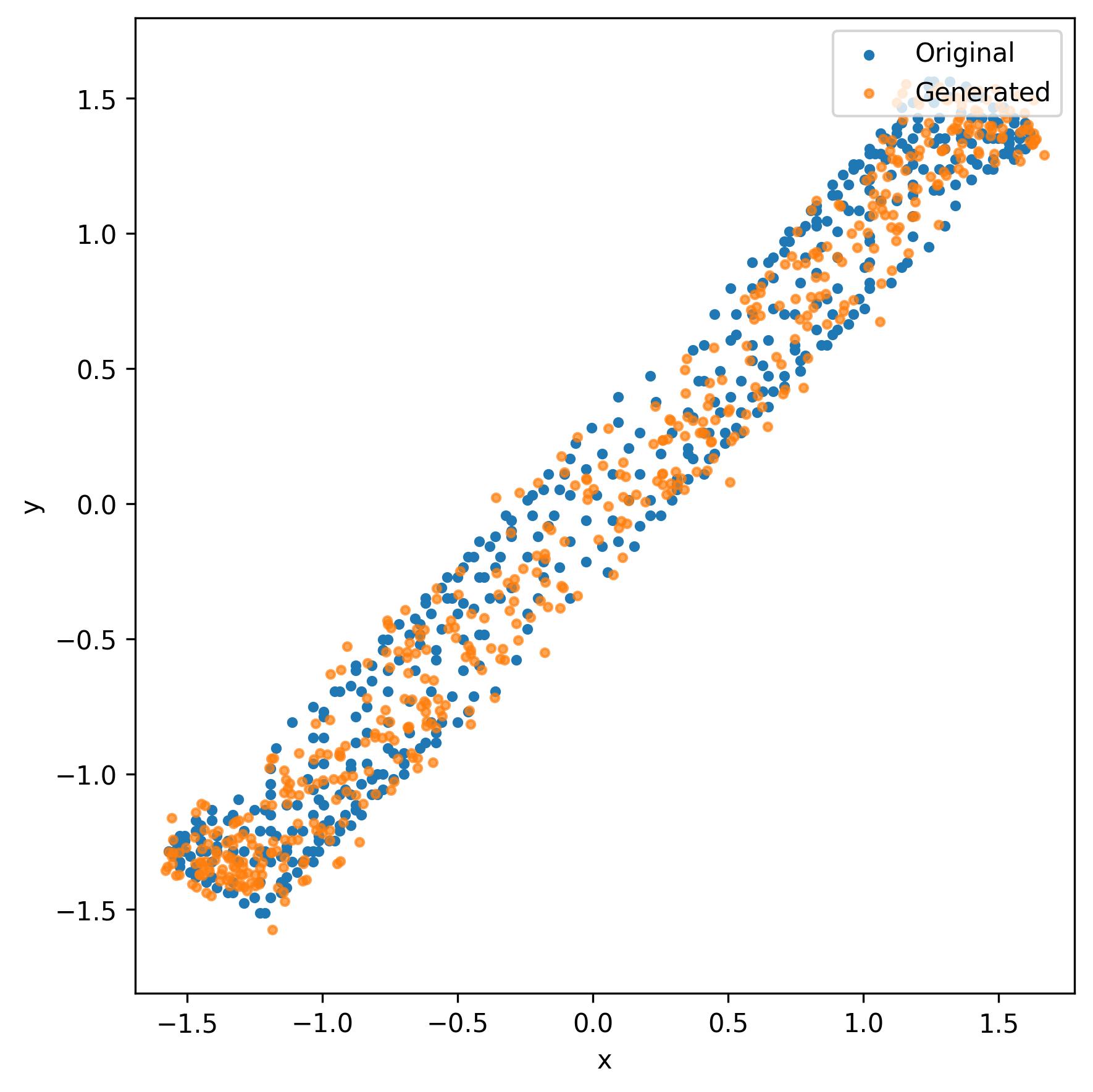}
&
\includegraphics[width=0.31\textwidth]{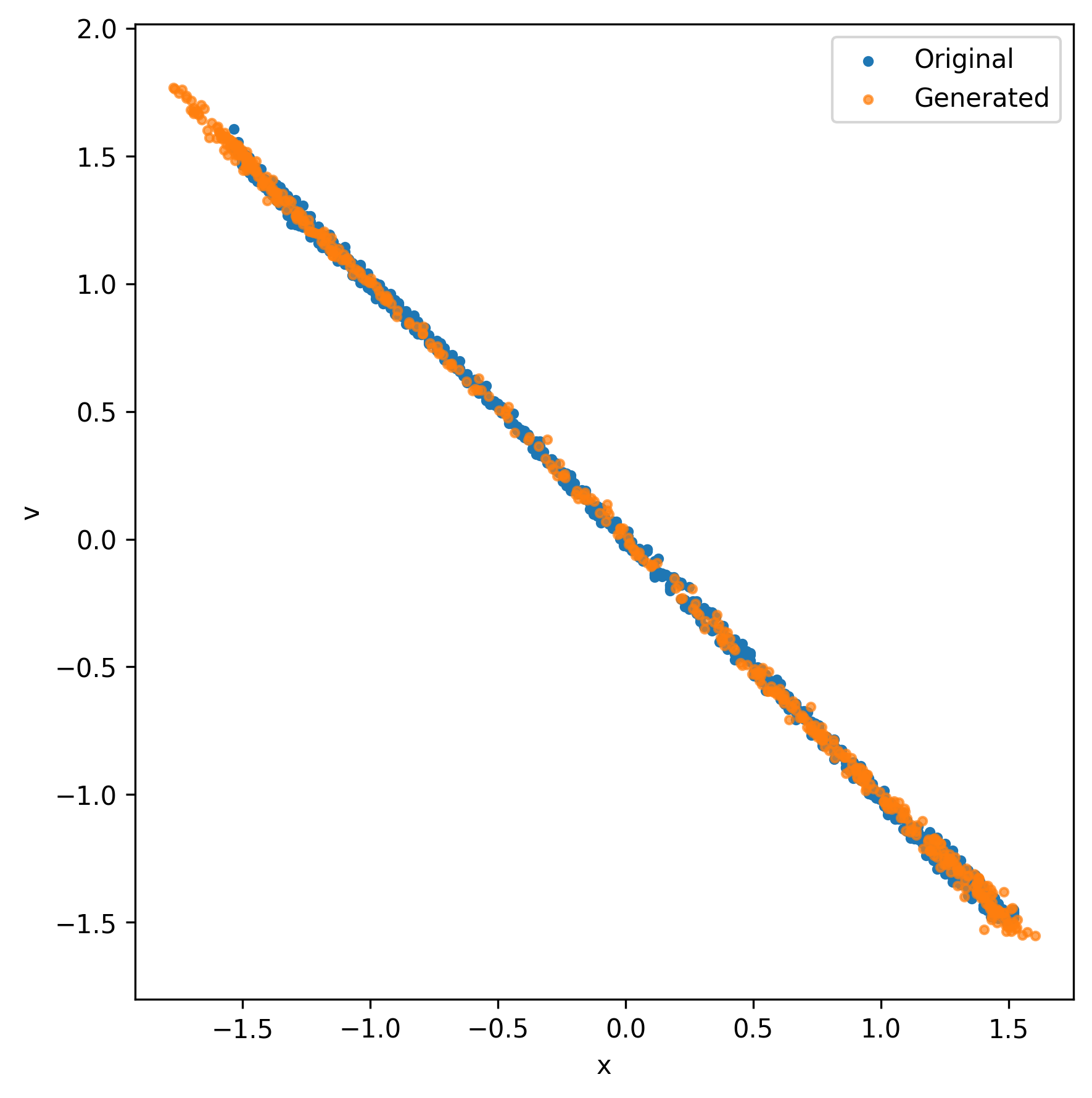}
&
\includegraphics[width=0.31\textwidth]{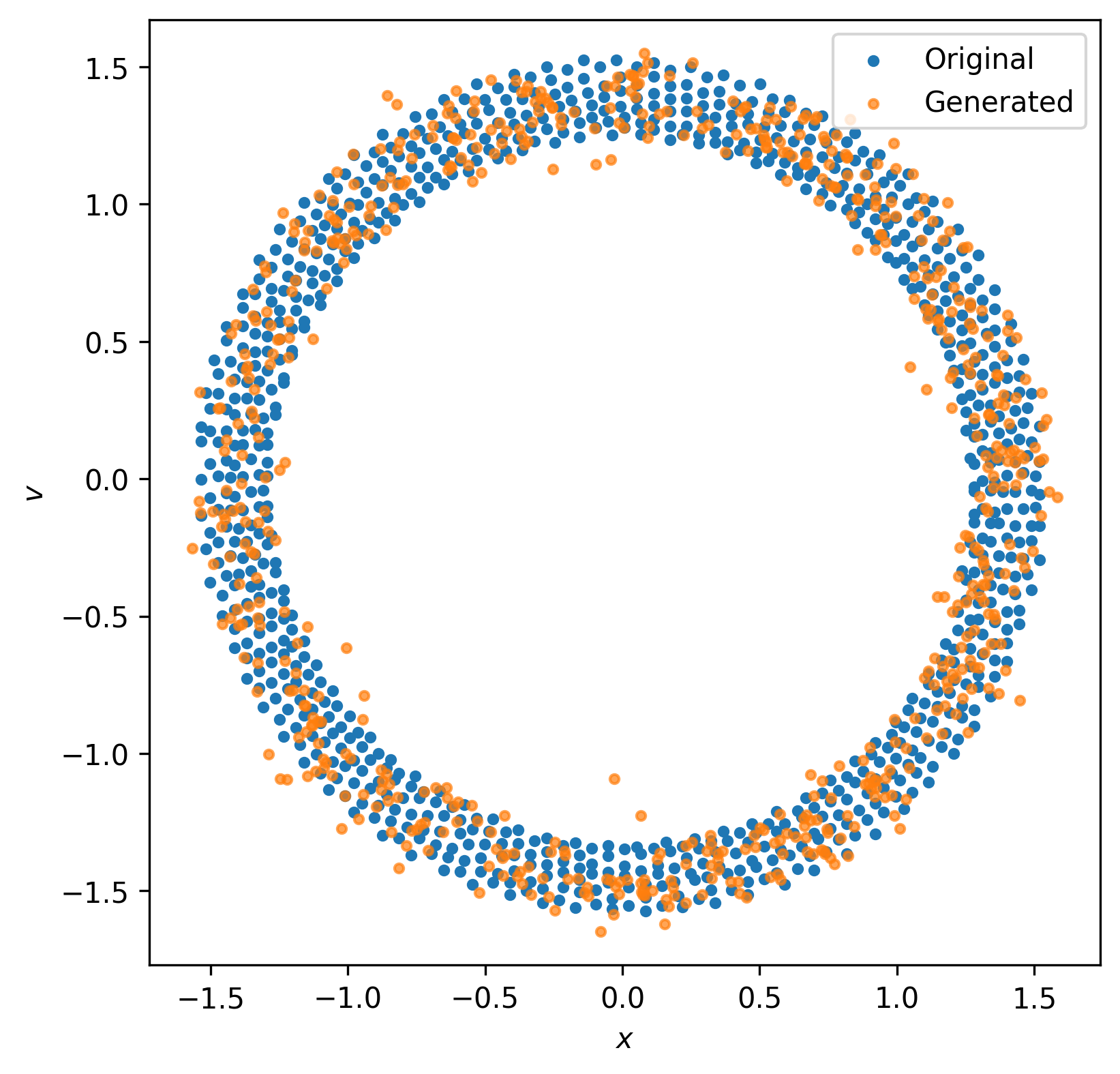}
\\[-1pt]

\includegraphics[width=0.31\textwidth]{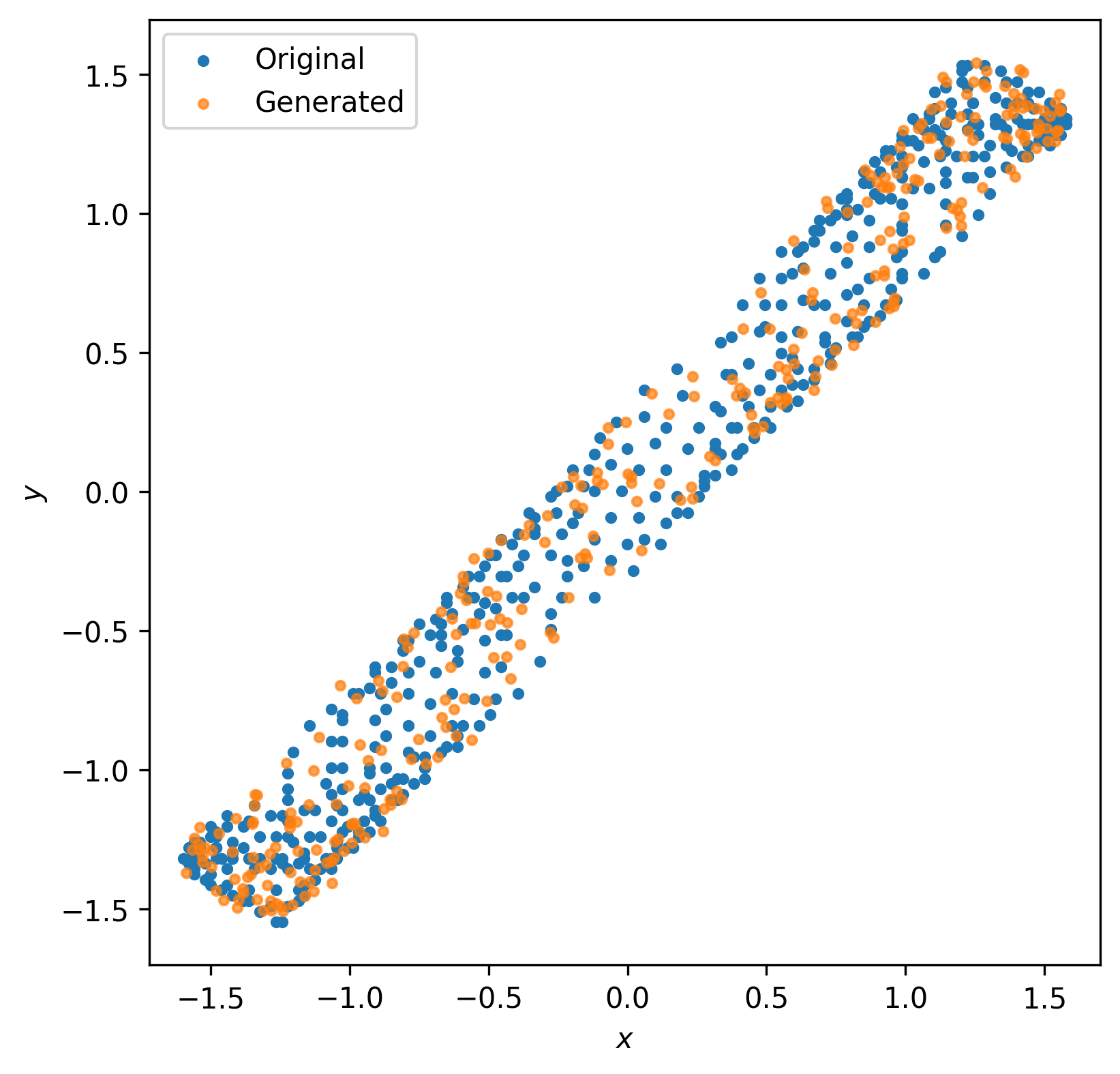}
&
\includegraphics[width=0.31\textwidth]{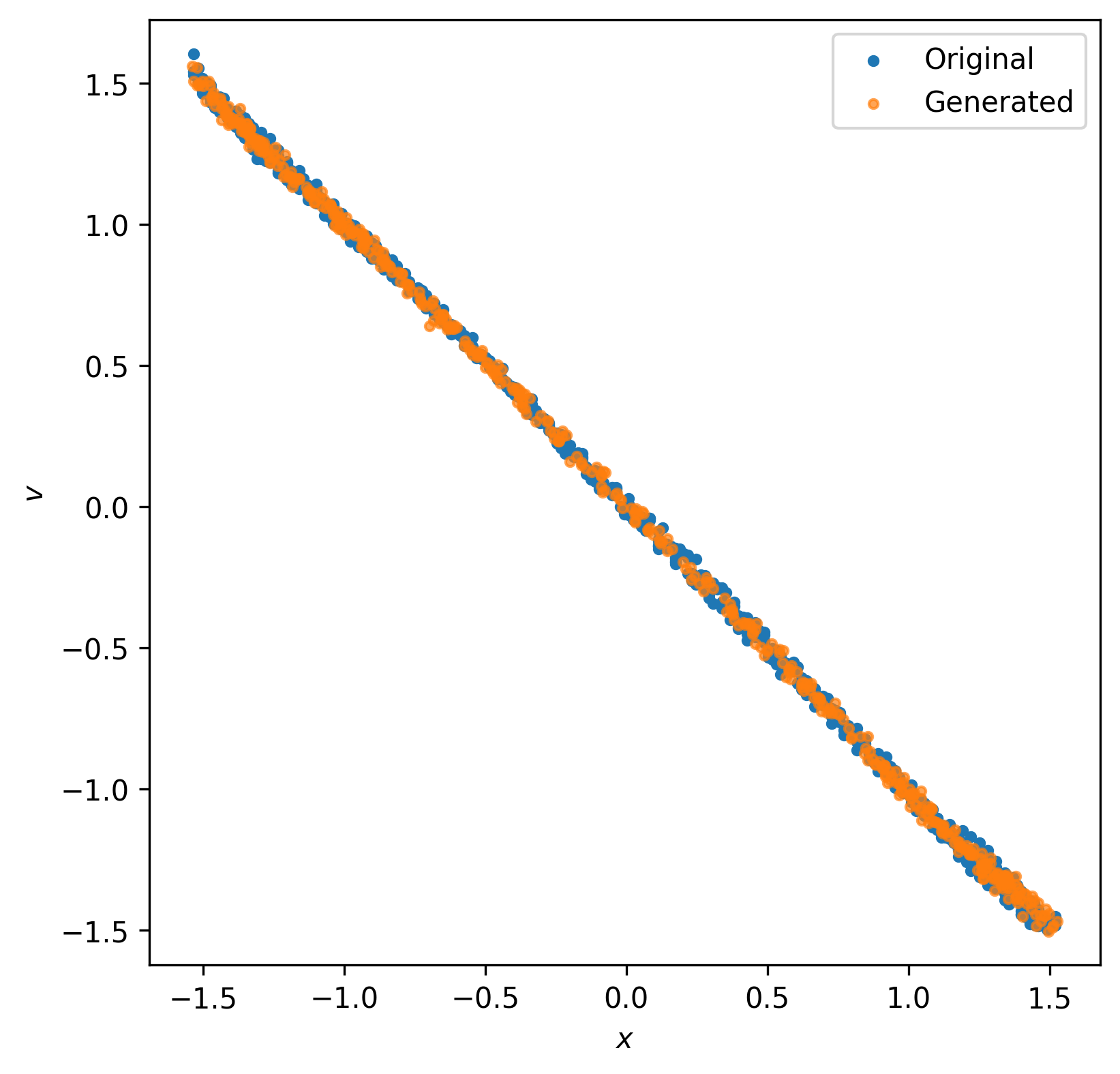}
&
\includegraphics[width=0.31\textwidth]{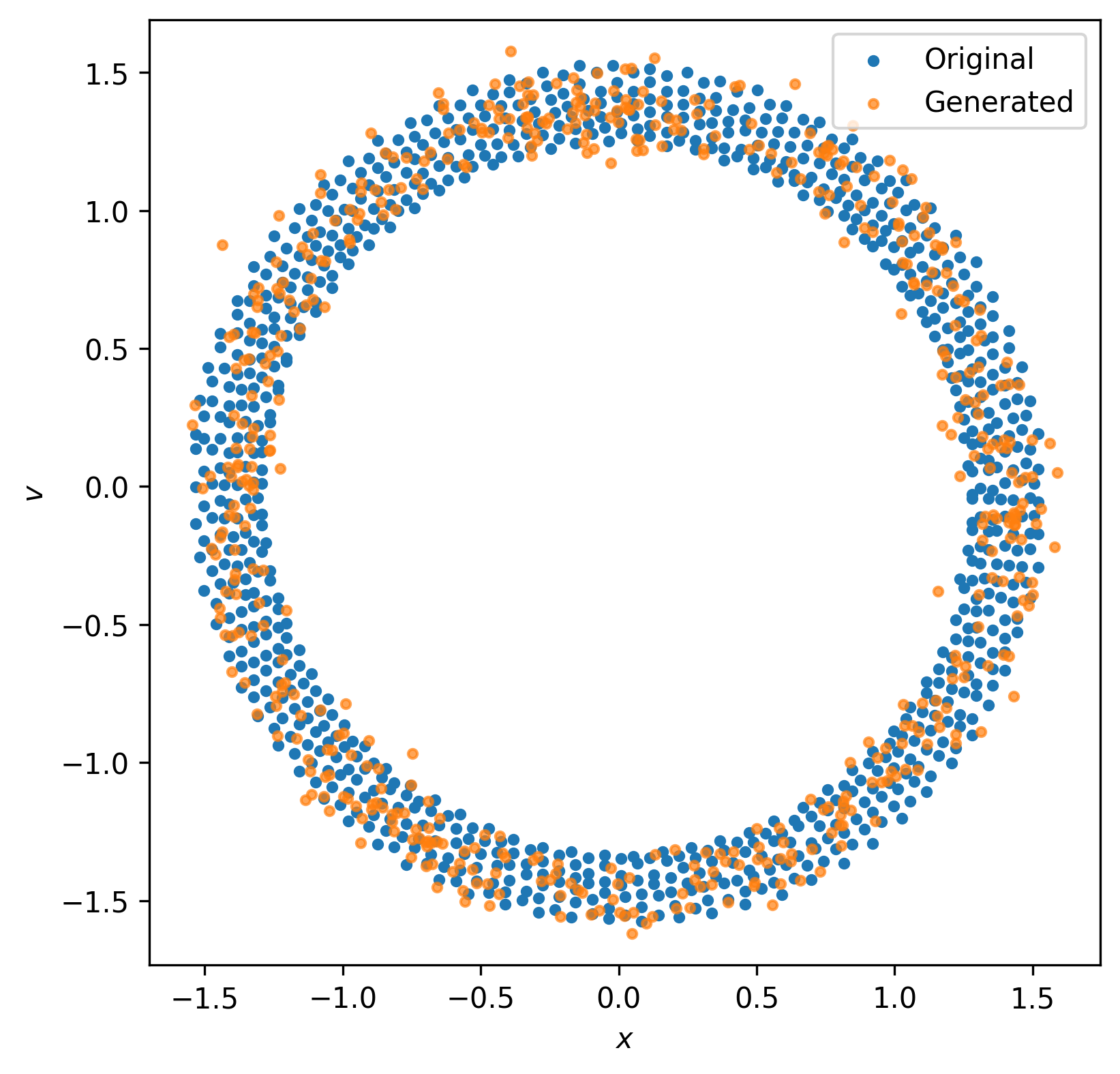}
\\[8pt]

% ===== Second group: PA, PC, PH =====

\textbf{PA} & \textbf{PC} & \textbf{PH} \\[3pt]

\includegraphics[width=0.31\textwidth]{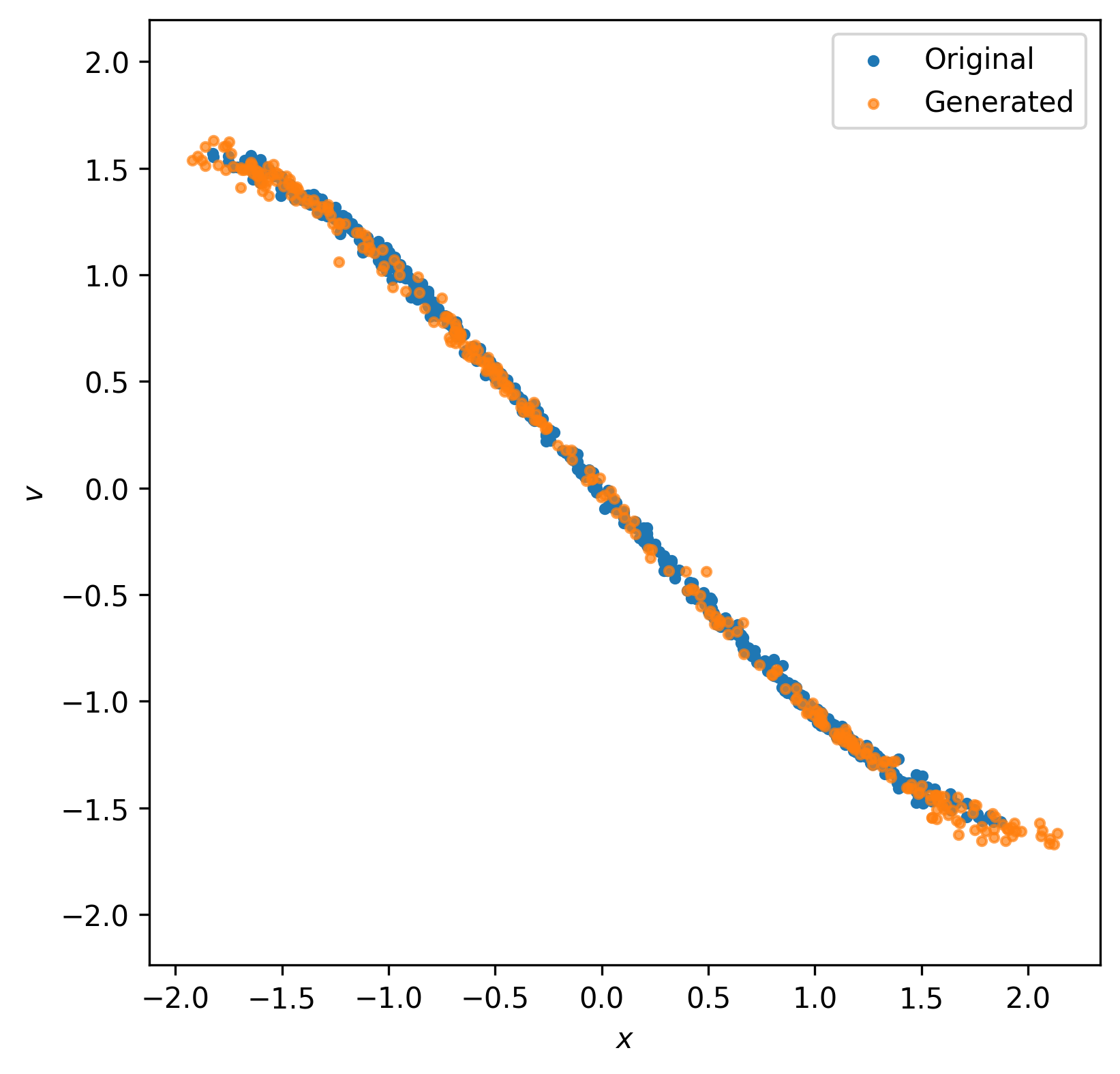}
&
\includegraphics[width=0.31\textwidth]{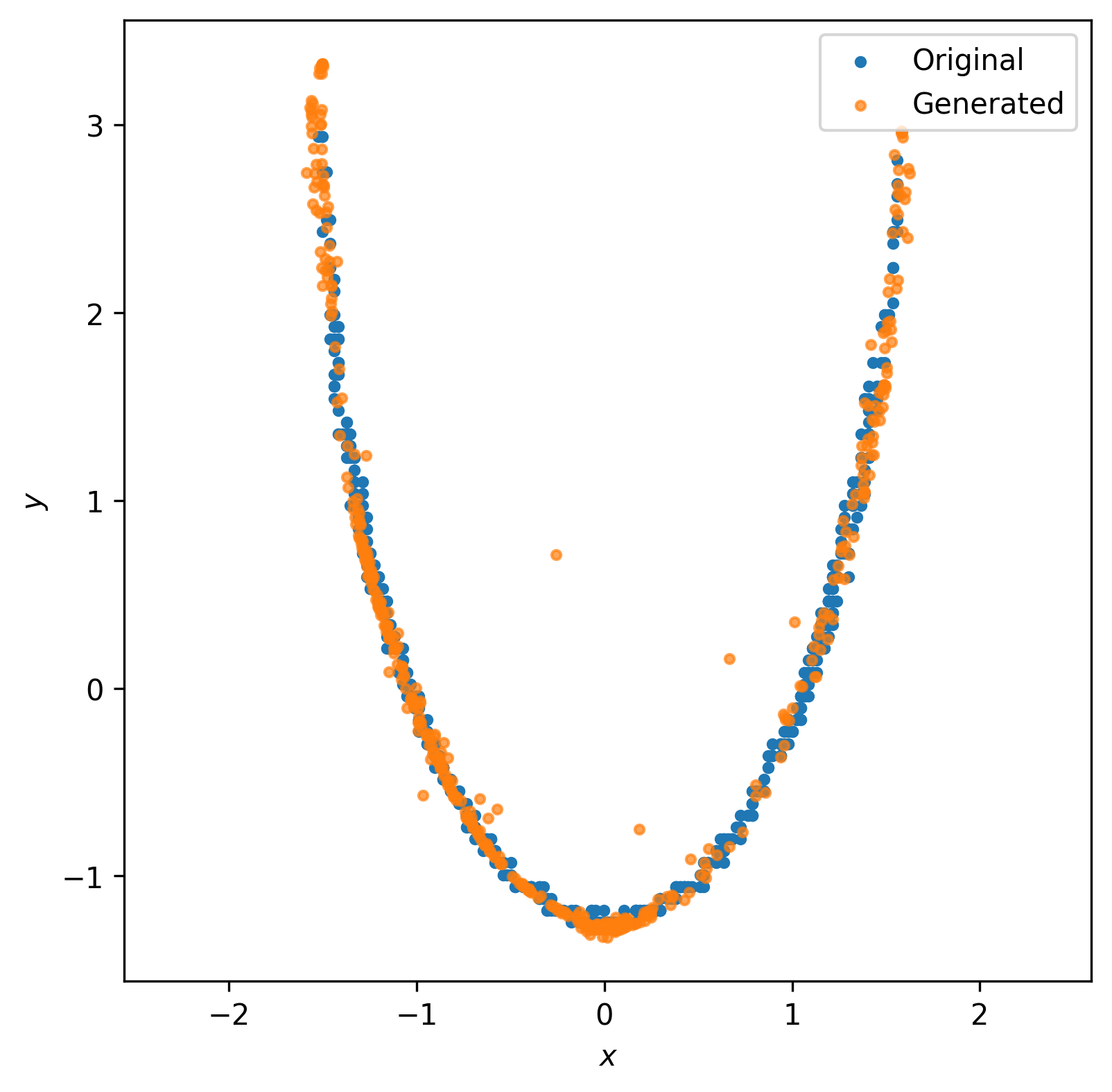}
&
\includegraphics[width=0.31\textwidth]{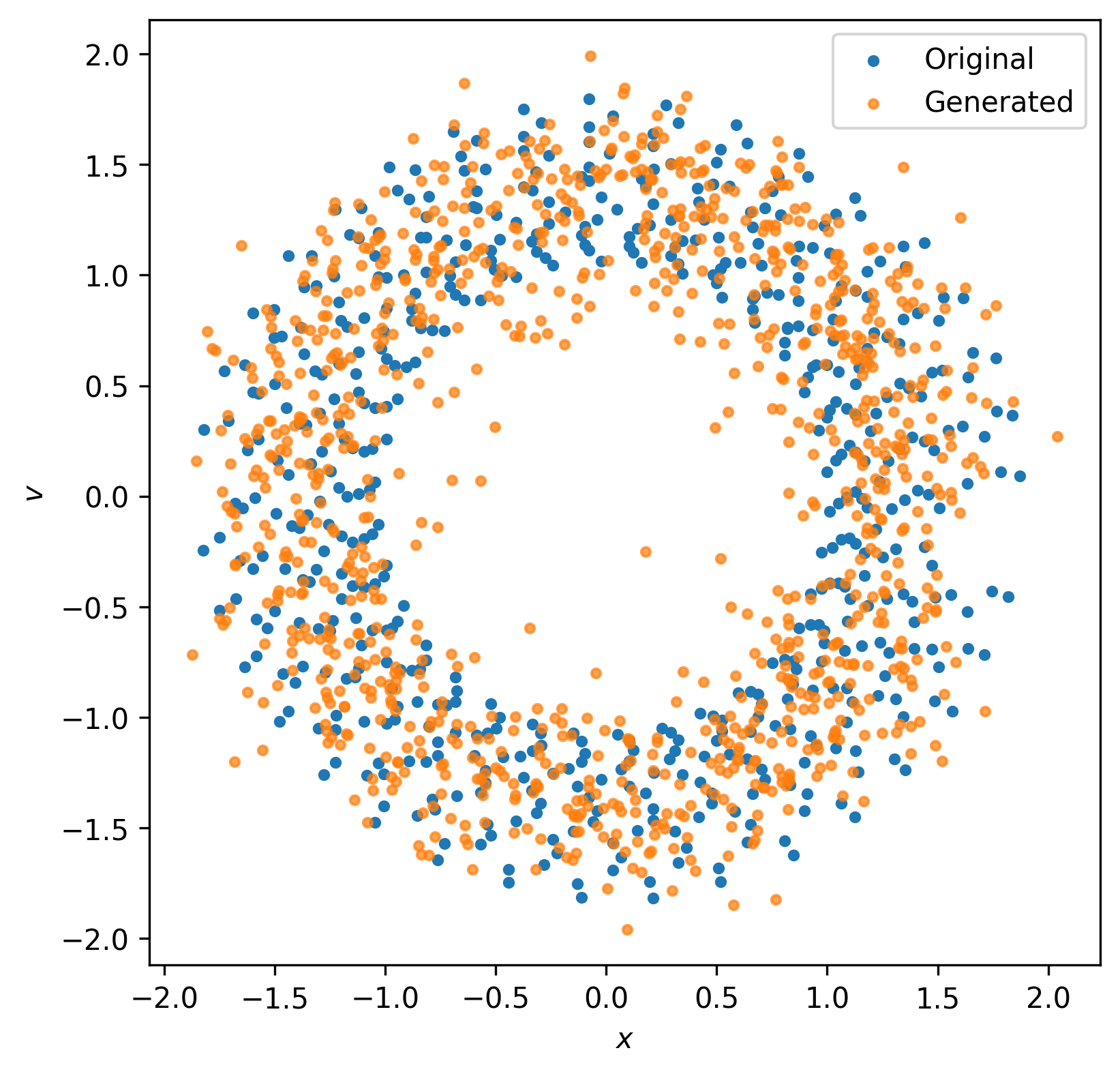}
\\[-1pt]

\includegraphics[width=0.31\textwidth]{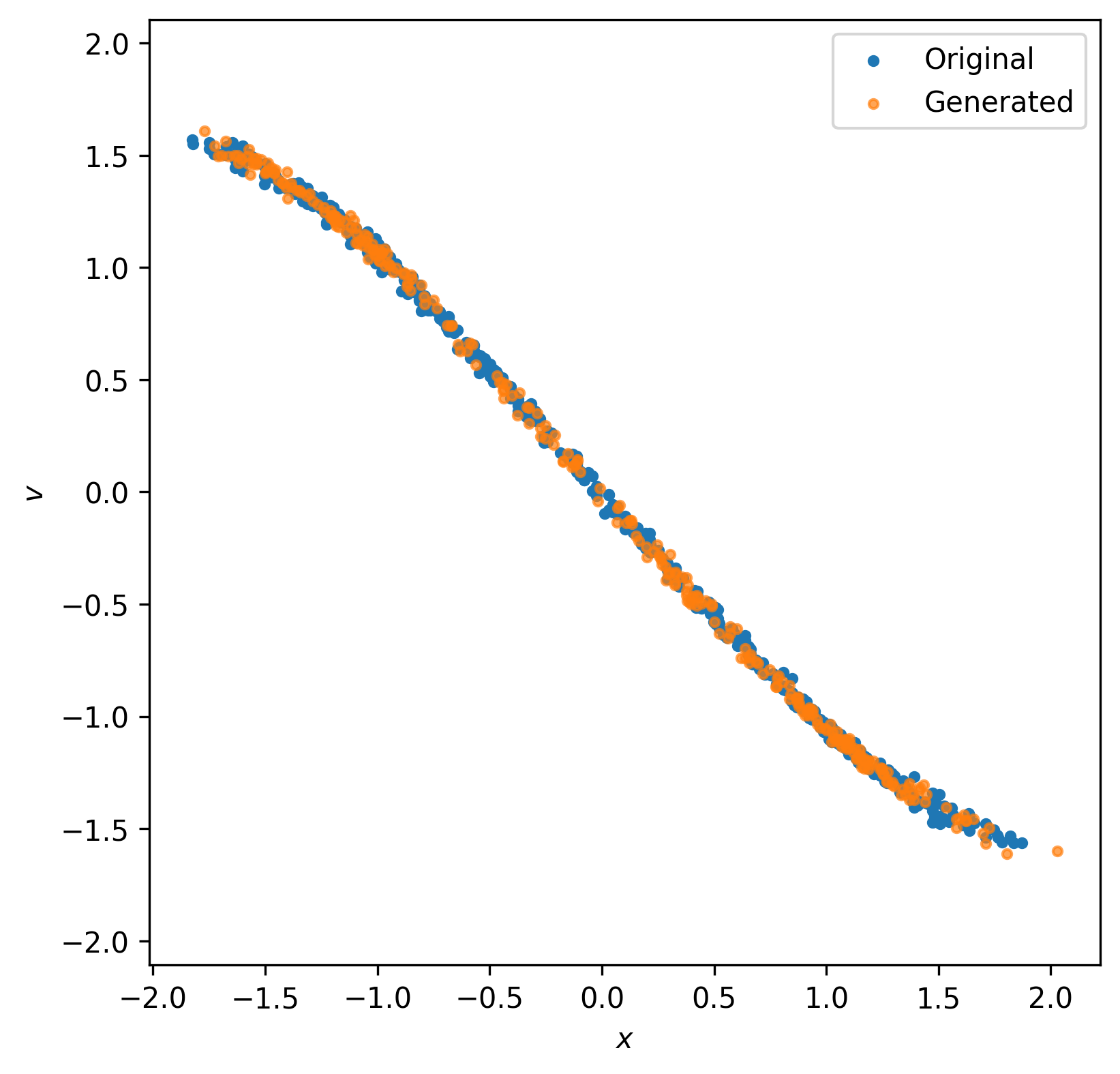}
&
\includegraphics[width=0.31\textwidth]{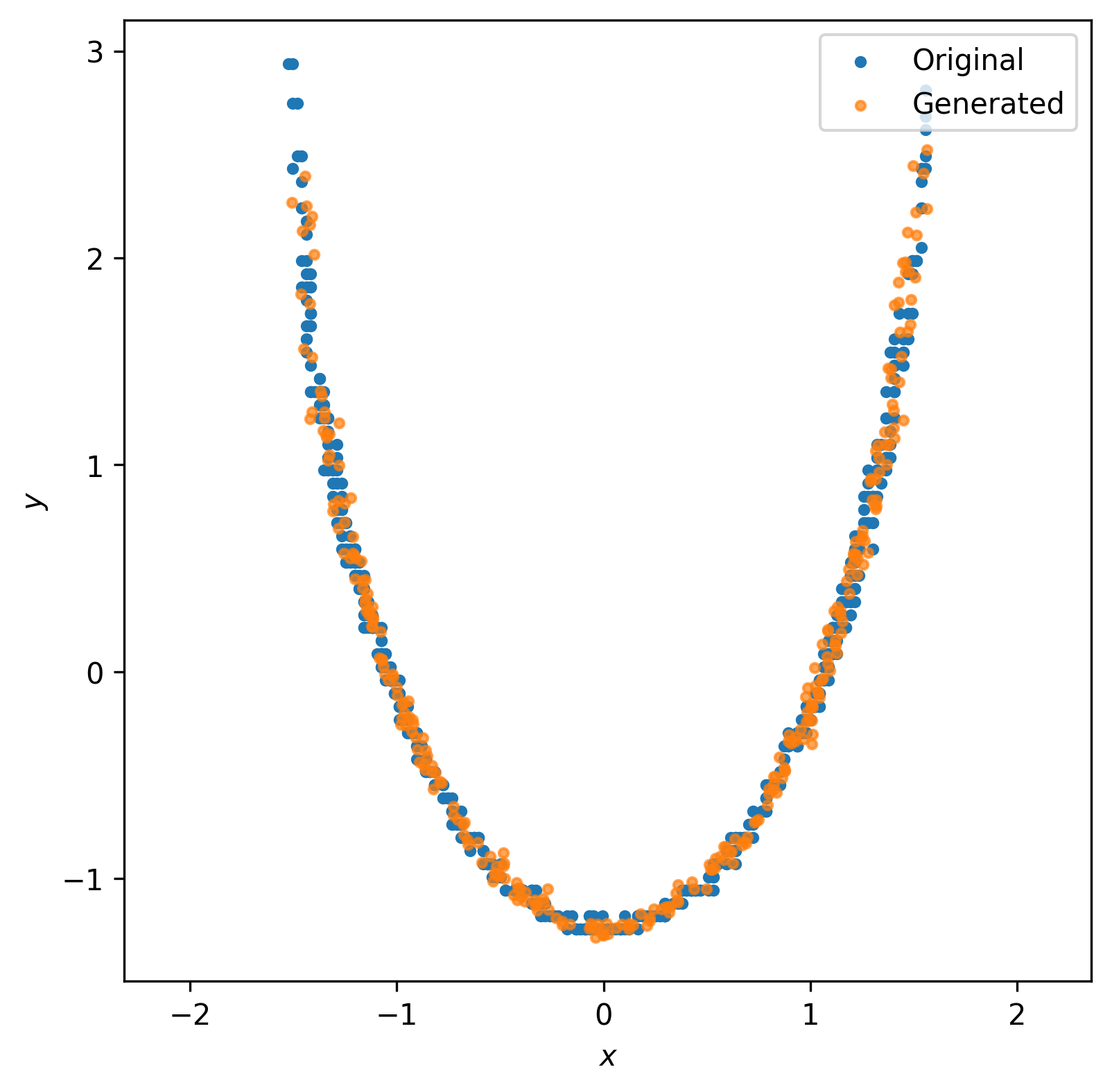}
&
\includegraphics[width=0.31\textwidth]{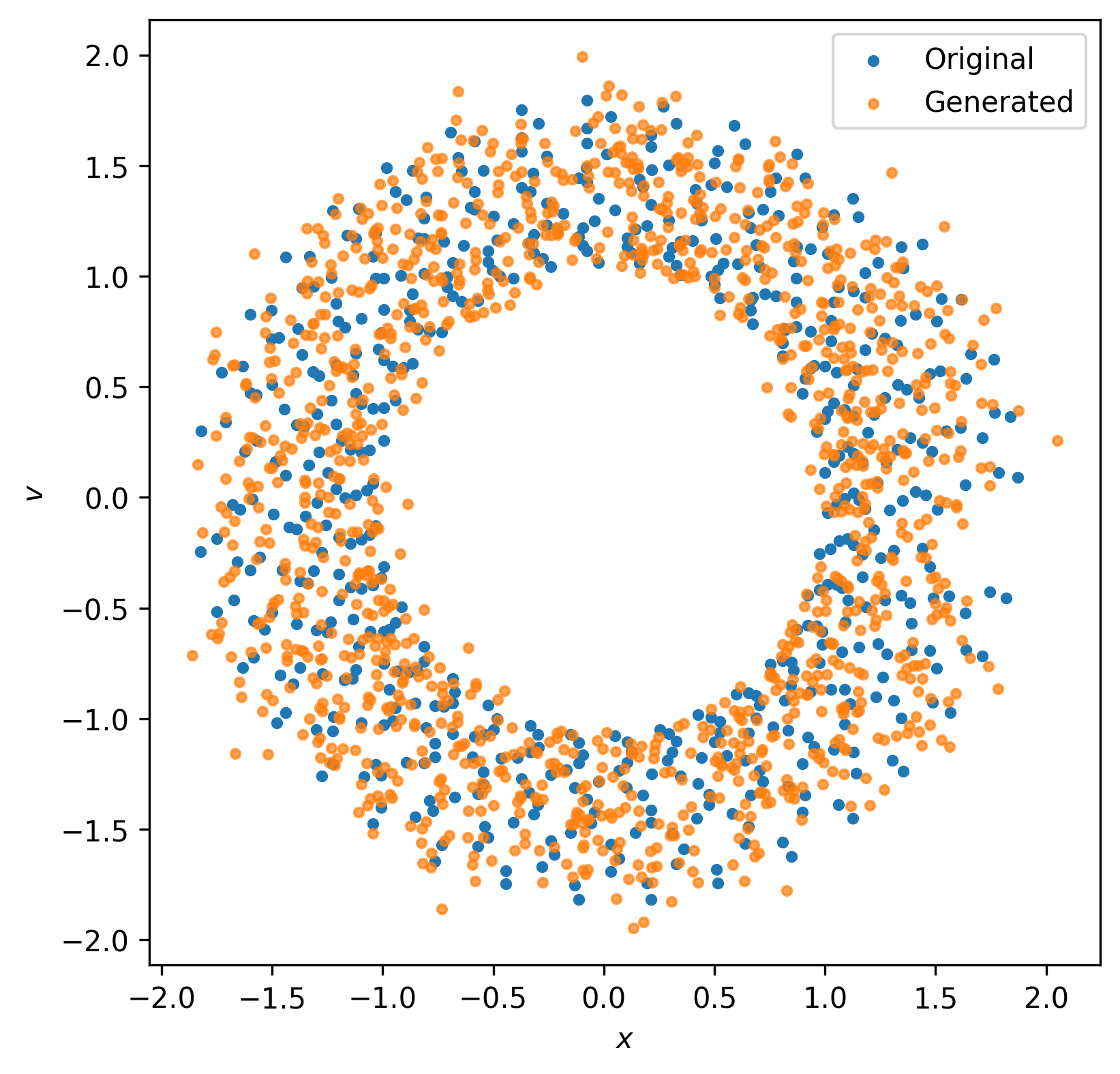}

\end{tabular}

\caption{
Qualitative comparison of DDPM and SCDM on six physical
datasets. For each dataset, the upper and lower panels
show DDPM and SCDM results, respectively.
Blue and orange points represent original and generated
samples, respectively.}

\label{fig:ddpm_scdm_qualitative}
\end{figure*}

As shown in Figure~\ref{fig:ddpm_scdm_qualitative}, both methods capture the overall geometric structures of the physical data, while SCDM generally exhibits closer alignment with the original distributions. In particular, SCDM effectively reproduces the characteristic structures of different systems, including the tilted rectangular pattern in DL and the nonlinear trajectories and circular distributions in the other datasets. These results further demonstrate the effectiveness of structure-aware compression in preserving the underlying geometric structures of heterogeneous physical data.

\section{Sensitivity to Subspace Dimension}
\label{rank}

\begin{figure*}[h]
    \centering
    \begin{subfigure}[b]{0.32\textwidth}
        \centering
        \includegraphics[width=\textwidth]{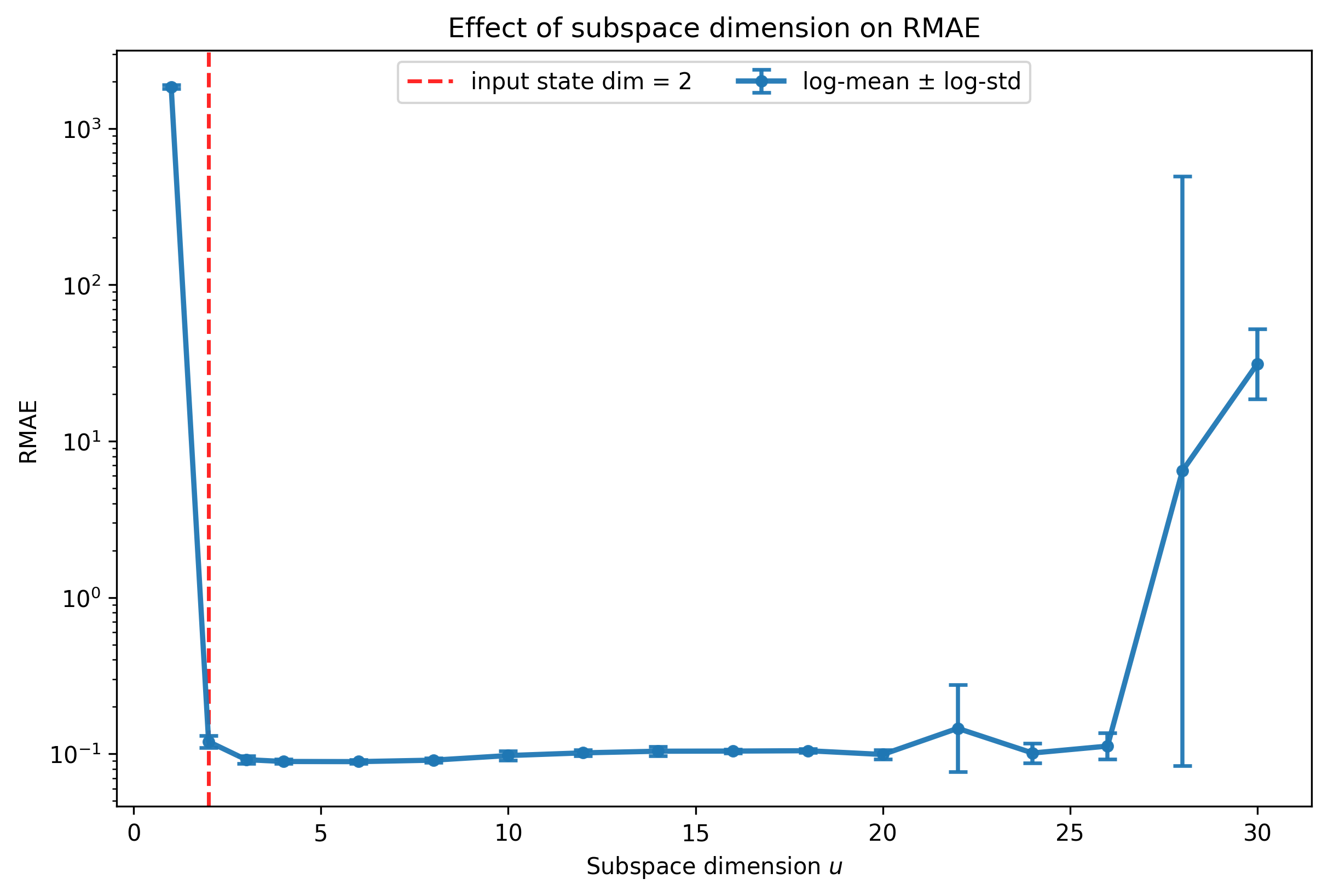}
        \caption{RMAE}
        \label{fig:rlh_rank_rmae}
    \end{subfigure}
    \hfill
    \begin{subfigure}[b]{0.32\textwidth}
        \centering
        \includegraphics[width=\textwidth]{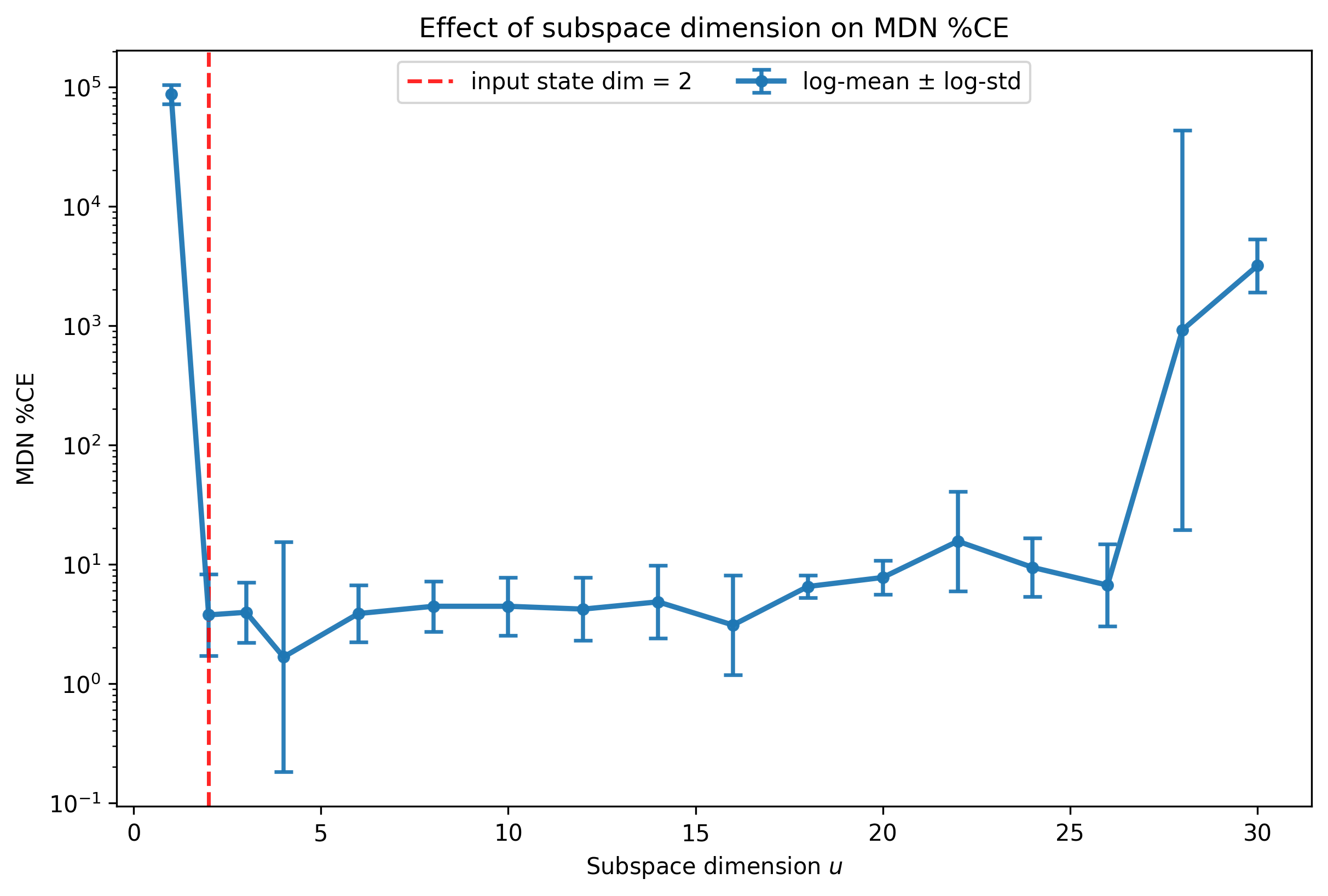}
        \caption{MDN \%CE}
        \label{fig:rlh_rank_mdnce}
    \end{subfigure}
    \hfill
    \begin{subfigure}[b]{0.32\textwidth}
        \centering
        \includegraphics[width=\textwidth]{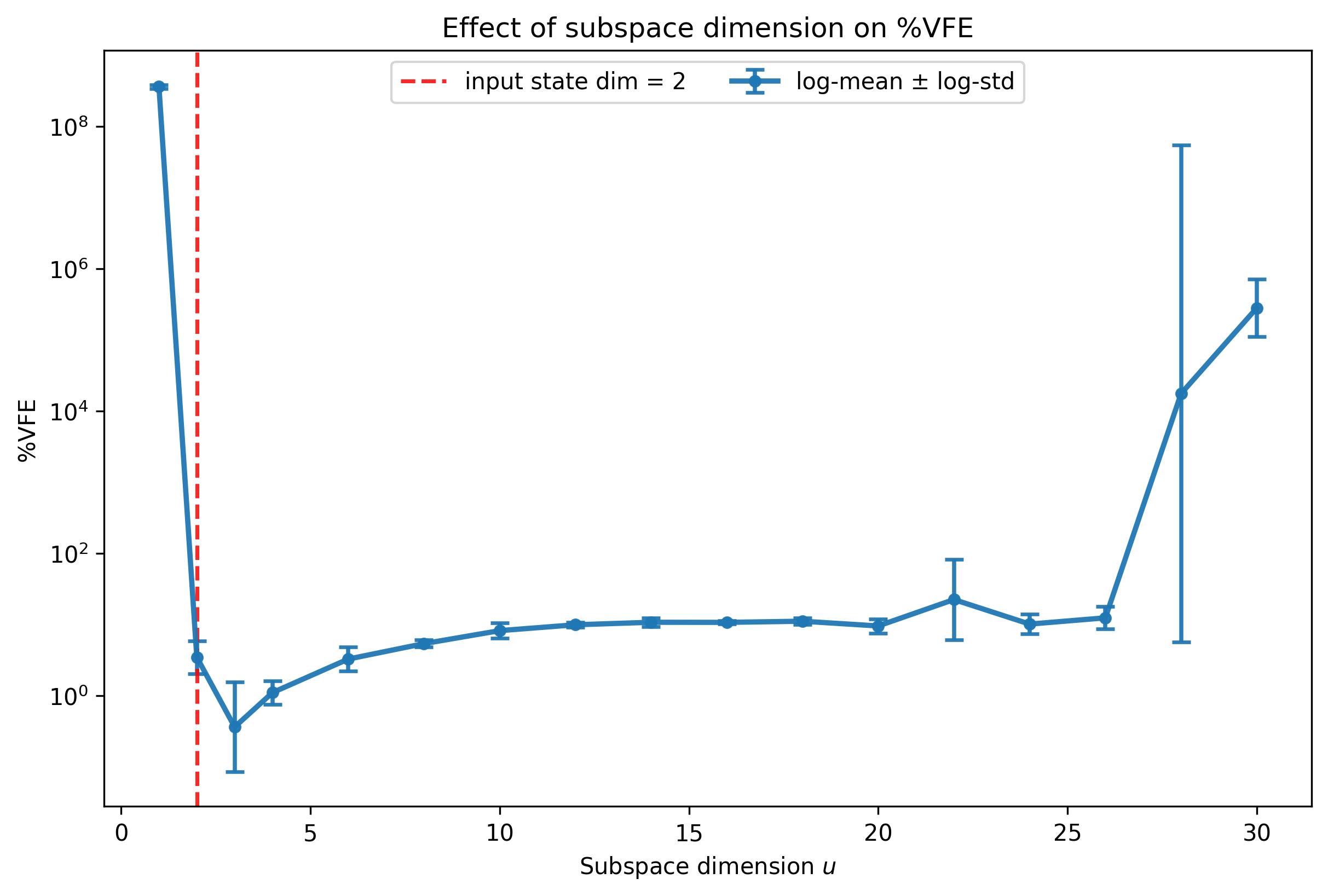}
        \caption{\%VFE}
        \label{fig:rlh_rank_vfe}
    \end{subfigure}
    \caption{
    Effect of the subspace dimension $u$ on the generation quality of the  single linear oscillator without acceleration dataset.
    }
    \label{fig:rlh_rank_sensitivity}
\end{figure*}

\begin{figure*}[h]
    \centering
    \begin{subfigure}[b]{0.32\textwidth}
        \centering
        \includegraphics[width=\textwidth]{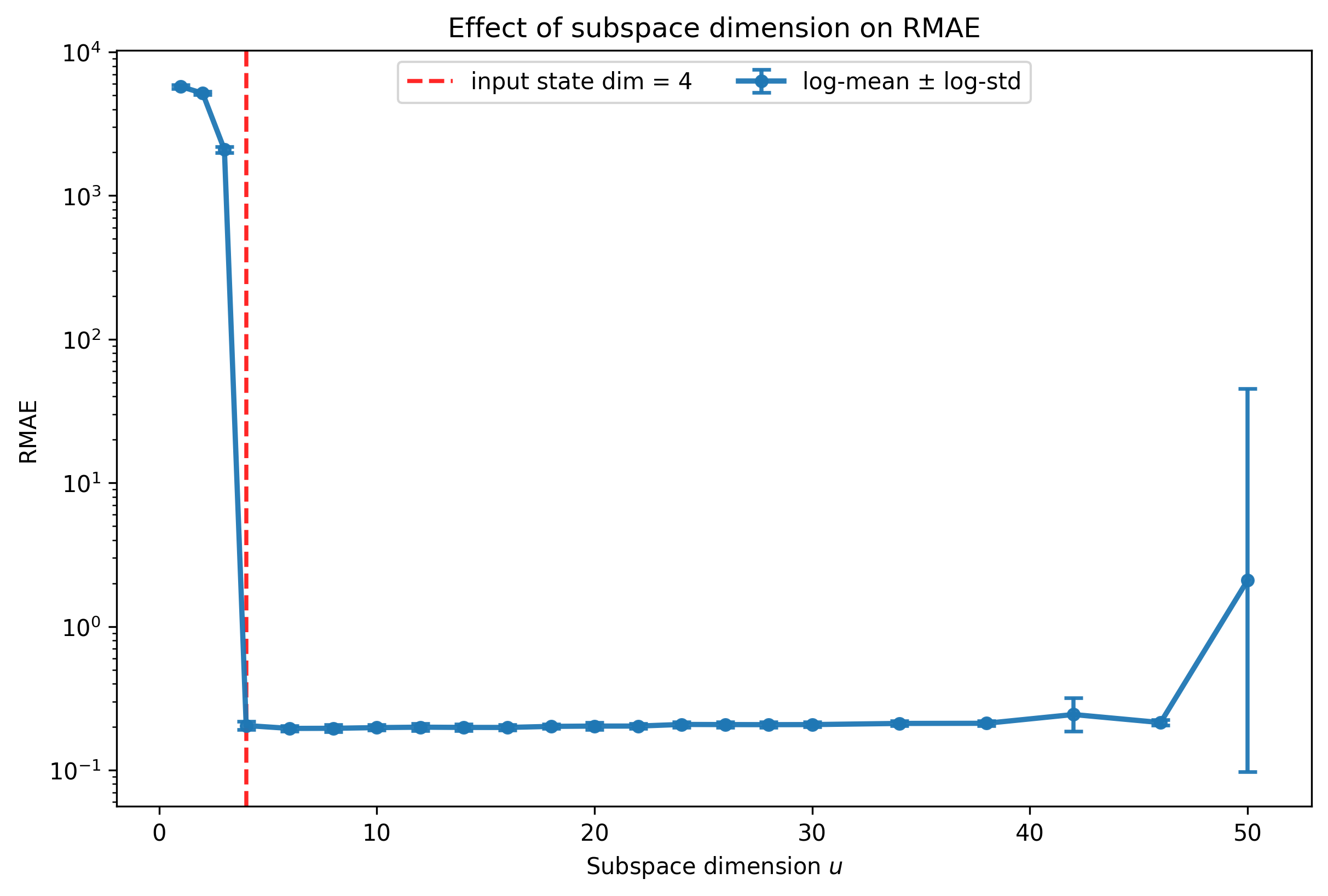}
        \caption{RMAE}
        \label{fig:dl_rank_rmae}
    \end{subfigure}
    \hfill
    \begin{subfigure}[b]{0.32\textwidth}
        \centering
        \includegraphics[width=\textwidth]{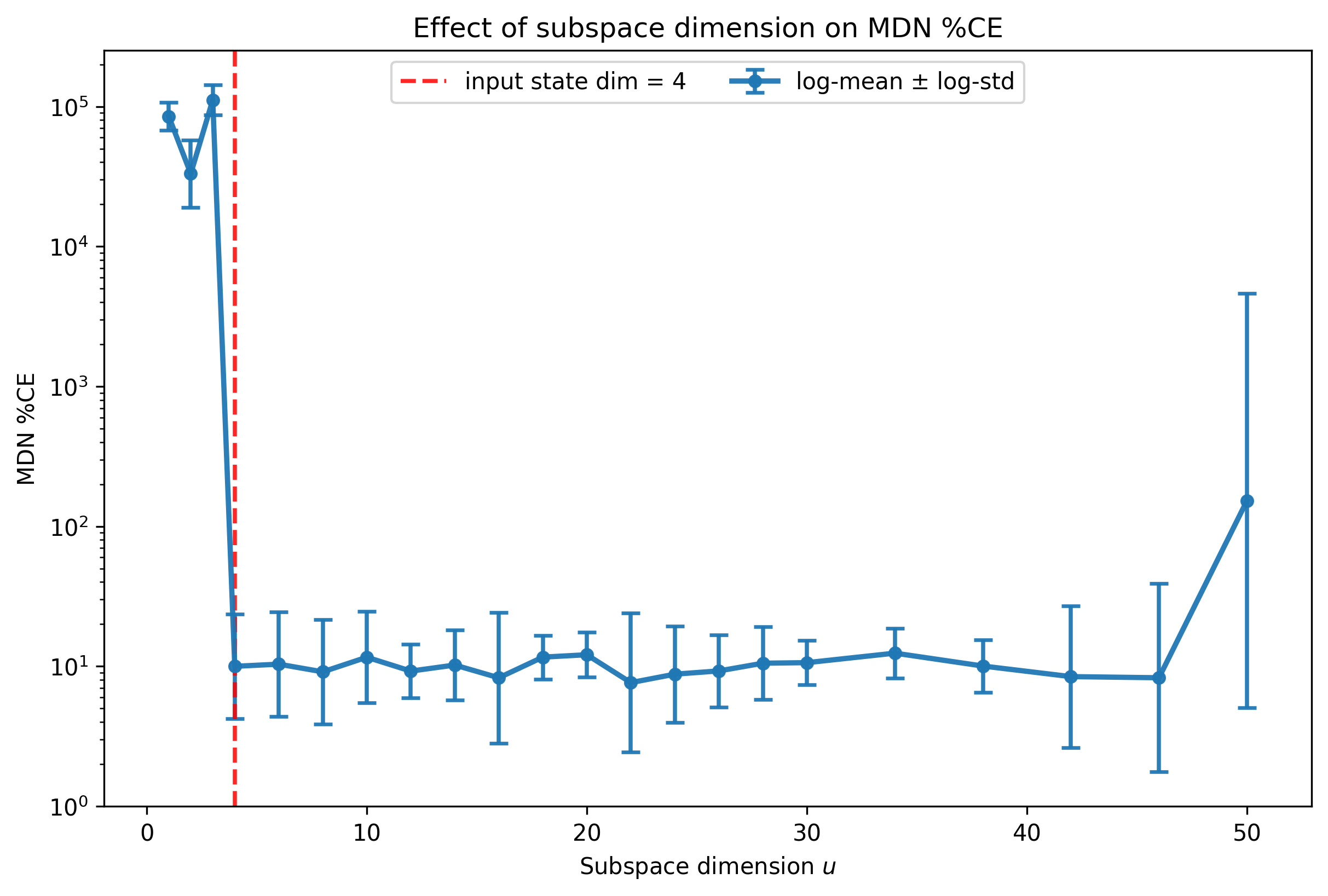}
        \caption{MDN \%CE}
        \label{fig:dl_rank_mdnce}
    \end{subfigure}
    \hfill
    \begin{subfigure}[b]{0.32\textwidth}
        \centering
        \includegraphics[width=\textwidth]{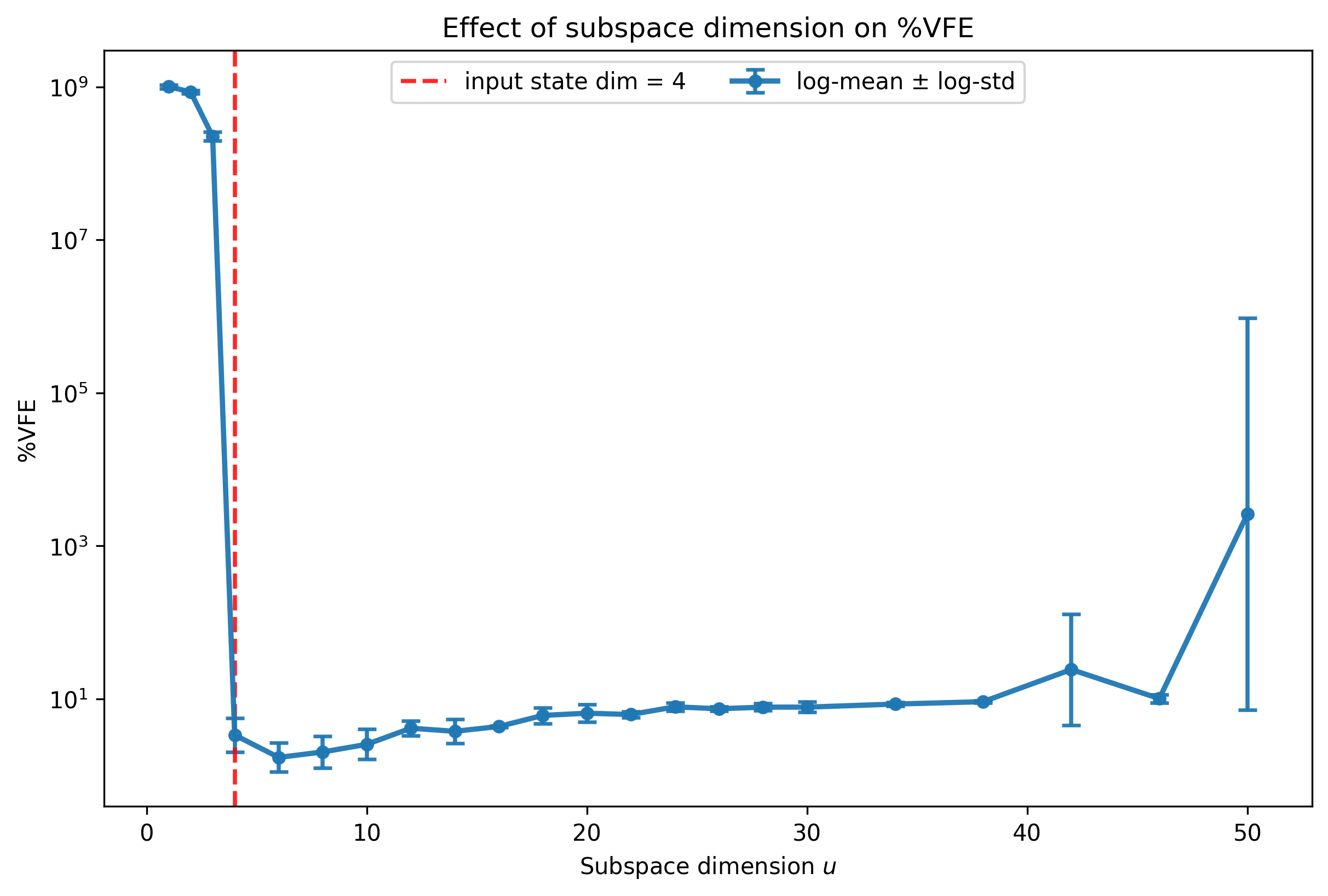}
        \caption{\%VFE}
        \label{fig:dl_rank_vfe}
    \end{subfigure}
    \caption{
    Effect of the subspace dimension $u$ on the generation quality of the double linear oscillator dataset. A similar sensitivity pattern can be observed.
    }
    \label{fig:dl_rank_sensitivity}
\end{figure*}

As shown in Fig.~\ref{fig:rlh_rank_sensitivity} and Fig.~\ref{fig:dl_rank_sensitivity}, the model exhibits a similar trend: when $u$ is too small, the subspace cannot sufficiently cover the underlying state variables, leading to severe degradation in generation quality. After $u$ reaches a moderate range, the performance becomes relatively stable, while excessively large $u$ may weaken the structural constraint and introduce unstable generation behavior.

\section{Subspace Structural Analysis }
\label{app:pa_interpretability}
We provide an additional interpretability analysis on the pendulum in angular coordinates (PA). Similar to the LA case, for each learned dimension we use its mean response as a scalar summary and compare it with both raw physical variables and formula-based targets. For PA $(\theta,\omega,\alpha)$, the identified state quantity is $\alpha=-1.259156\,\sin(\theta)-0.007308\,\omega+0.016095,$ and the identified energy quantity is $E=\theta^2+\omega^2.$ These targets are used to examine whether the learned subspace representation captures physically meaningful structure beyond directly observed variables. In particular, by comparing the settings with and without explicit acceleration, we find that some learned dimensions remain strongly aligned with the state-related quantity even when $\alpha$ is removed from the observations. This suggests that the representation can still recover acceleration-related state information from $(\omega,\theta)$ alone.

\begin{figure*}[h]
    \centering
    \includegraphics[
        width=0.98\textwidth,
        trim=3cm 19cm 3cm 2.5cm,
        clip
    ]{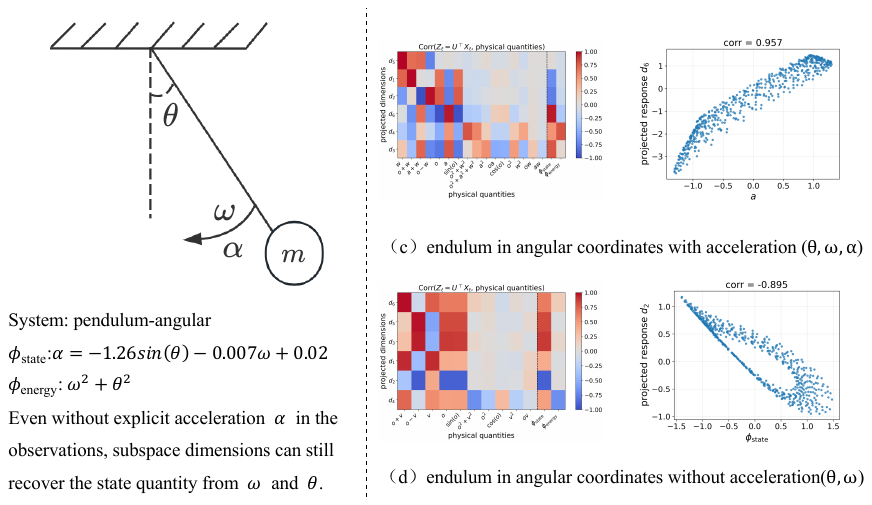}
    \caption{Interpretability analysis of dimensions in learned low-dimensional subspace for two physical systems: the pendulum in angular coordinates (PA). 
    In each panel, the left part shows the system schematic, the middle part reports the correlation heatmap between dimensions in learned subspace  and candidate physical targets, and the right part visualizes the representative relation between a selected dimension and state equation.}
\end{figure*}

\section{CIFAR10}
\label{ci}
\begin{figure}[t]
    \centering
    \includegraphics[width=\linewidth]{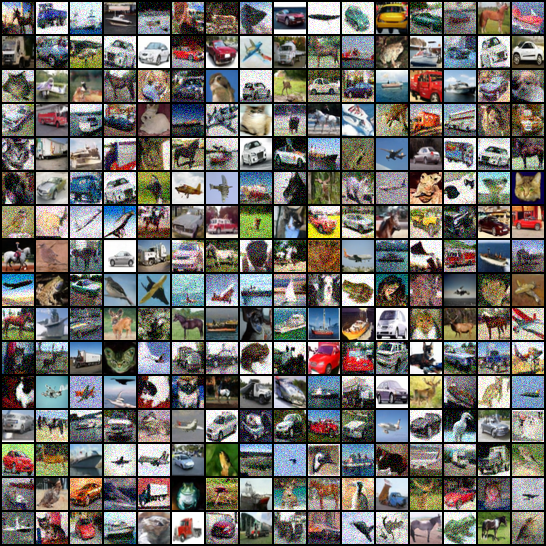}
    \caption{
        Visualization of CIFAR-10 training samples under
        50\% data corruption. Gaussian noise with a fixed
        standard deviation of $\sigma=0.1$ is added to
        50\% of the training images.
x       }
    \label{fig:clean_vs_noisy50}
\end{figure}

\begin{figure}[htbp]
    \centering
    \setlength{\tabcolsep}{3pt}
    \renewcommand{\arraystretch}{1.1}
    \begin{tabular}{cc}
        \textbf{DDPM} & \textbf{SCDM} \\[0.3em]

        \includegraphics[width=0.43\textwidth]{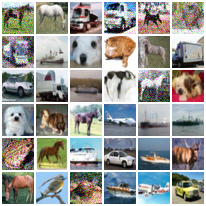} &
        \includegraphics[width=0.43\textwidth]{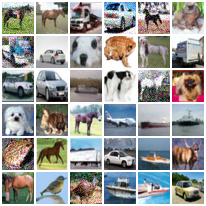} \\
        \multicolumn{2}{c}{(a)  Generated samples under 30\% noise} \\[0.5em]

        \includegraphics[width=0.43\textwidth]{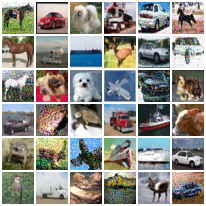} &
        \includegraphics[width=0.43\textwidth]{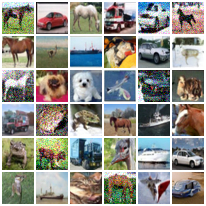} \\
        \multicolumn{2}{c}{(b) Generated samples under 40\% noise} \\[0.5em]

        \includegraphics[width=0.43\textwidth]{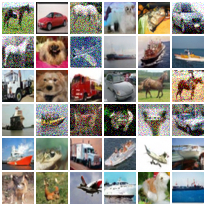} &
        \includegraphics[width=0.43\textwidth]{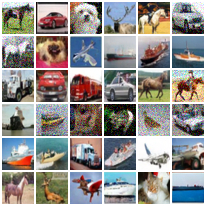} \\
        \multicolumn{2}{c}{(c) Generated samples under 50\% noise} \\[0.5em]

    \end{tabular}

    \caption{
        Qualitative comparison of samples generated by DDPM and SCDM on CIFAR-10 under different training-data corruption ratios (30\%, 40\%, and 50\%).
    }
    \label{fig:cifar10_generated_samples}
\end{figure}

To supplement the quantitative results in the main text, we provide additional CIFAR-10 results in this appendix. Table~\ref{tab:cifar_noisy_appendix} provides additional quantitative comparisons under severe noisy training data. Under even more severe noisy training conditions, SCDM still shows consistently smaller FID degradation relative to the clean-training setting. Figure~\ref{fig:clean_vs_noisy50} shows examples of the noisy training data under 50\% corruption, illustrating the severity of the injected Gaussian perturbations. Figure~\ref{fig:cifar10_generated_samples} presents a qualitative comparison of DDPM and SCDM on CIFAR-10 under different levels of training-data corruption (30\%, 40\% and 50\%).

\begin{table}[h]
\centering
\caption{FID and IS on CIFAR-10 under 60\% noisy training data. The last column reports the FID degradation relative to the clean-training setting (0\% noise) for each model.}
\label{tab:cifar_noisy_appendix}
\begin{tabular}{c l c c c}
\hline
\textbf{Noise (\%)} & \textbf{Model} & \textbf{FID} $\downarrow$ & \textbf{IS} $\uparrow$ & \textbf{FID Degradation} $\downarrow$ \\
\hline
60  & SCDM & \textbf{59.18} & \textbf{7.77 $\pm$ 0.05} & \textbf{56.32} \\
60  & DDPM & 68.88 & 6.96 $\pm$ 0.10 & 65.71 \\
60  & SC-VAE & 86.18 & 3.97 $\pm$ 0.05 & 81.77 \\
60  & Denoising Diffusion GAN & 61.59 & 7.01 $\pm$ 0.11 & 57.84 \\
\hline
\end{tabular}
\end{table}

\clearpage

\section{Experiment Results for Lifted Dimension on RLA Dataset}
\label{app:lift_full_results}
In this section, we provide the experiment results for the stability of the lifted dimension  on the RLA dataset. For each lifted dimension $D \in \{8,12,16,32,64,128\}$, we report the RMAE, MDN \%CE, and \%VFE values over 30 random seeds. These results complement the summary statistics in Table~\ref{tab:random_lift_robustness}. These results more clearly show that when the lifted dimension $D$ is very small, the model occasionally exhibits unstable runs, where a few random seeds produce collapsed samples and thus extremely large metric values.

\begin{table}[h]
\centering
\footnotesize
\setlength{\tabcolsep}{3.5pt}
\renewcommand{\arraystretch}{0.98}
\caption{Results for $D=8$ and $D=12$ over 30 random seeds.}
\label{tab:lift_full_D8_D12}
\begin{tabular}{c c c c @{\hspace{1.5em}} c c c}
\hline
\multirow{2}{*}{Seed} 
& \multicolumn{3}{c}{$D=8$} 
& \multicolumn{3}{c}{$D=12$} \\
\cline{2-4}\cline{5-7}
& RMAE ($\times 10^{-2}$) & MDN \%CE & \%VFE
& RMAE ($\times 10^{-2}$) & MDN \%CE & \%VFE \\
\hline
1  & 25.38 & 3.90 & -3.97 & 26.31 & 4.82 & -5.00 \\
2  & 26.20 & 2.76 & -4.03 & 25.29 & 5.62 & -4.13 \\
3  & 2793.29 & 2771.97 & +1913780.82 & 25.52 & 1.75 & -6.95 \\
4  & 26.59 & 2.43 & -3.17 & 26.76 & 2.25 & -3.93 \\
5  & 25.49 & 6.99 & -1.07 & 25.50 & 4.78 & -1.25 \\
6  & 3957.72 & 3935.91 & +2317146.41 & 25.66 & 12.80 & -6.27 \\
7  & 26.35 & 6.37 & -0.82 & 26.48 & 6.16 & -2.06 \\
8  & 24.91 & 11.40 & -0.48 & 25.04 & 11.73 & +0.20 \\
9  & 25.42 & 15.36 & -4.18 & 25.10 & 17.20 & -1.65 \\
10 & 25.04 & 5.17 & -6.13 & 24.55 & 7.54 & -2.79 \\
11 & 26.26 & 6.03 & +0.95 & 26.32 & 4.30 & -0.56 \\
12 & 12511.45 & 11538.13 & +9699816.53 & 25.97 & 8.24 & -2.96 \\
13 & 25.12 & 10.34 & -1.96 & 25.10 & 13.02 & -4.12 \\
14 & 25.93 & 11.50 & -4.62 & 25.84 & 5.05 & -0.55 \\
15 & 999.03 & 983.81 & +217397.74 & 25.69 & 11.59 & +1.60 \\
16 & 24.25 & 4.92 & -3.06 & 24.35 & 5.33 & +1.27 \\
17 & 24.82 & 15.61 & -5.45 & 23.85 & 6.24 & -4.32 \\
18 & 10616.12 & 10604.87 & +11709039.03 & 25.75 & 8.05 & -1.00 \\
19 & 25.26 & 8.03 & -2.40 & 25.26 & 7.68 & +0.93 \\
20 & 24.75 & 4.38 & -2.16 & 24.56 & 0.94 & -1.55 \\
21 & 25.82 & 0.81 & -4.60 & 25.34 & 6.64 & -2.44 \\
22 & 1965.68 & 1908.94 & +1465308.38 & 24.83 & 5.79 & -2.78 \\
23 & 25.26 & 8.22 & +0.26 & 24.74 & 1.38 & -0.65 \\
24 & 26.26 & 4.55 & -2.97 & 26.29 & 4.26 & +0.65 \\
25 & 25.53 & 13.52 & -4.47 & 25.52 & 11.61 & -2.54 \\
26 & 25.73 & 9.77 & -2.73 & 25.57 & 11.02 & -2.44 \\
27 & 26.24 & 6.86 & -2.34 & 39874.79 & 39850.33 & +2296423441.82 \\
28 & 26.35 & 6.31 & -1.11 & 26.16 & 7.32 & -3.70 \\
29 & 25.31 & 1.83 & -0.97 & 24.83 & 4.40 & +0.01 \\
30 & 25.25 & 5.02 & -4.31 & 25.18 & 8.20 & -1.87 \\
\hline
\end{tabular}
\end{table}

\begin{table}[h]
\centering
\scriptsize
\setlength{\tabcolsep}{3.5pt}
\renewcommand{\arraystretch}{0.98}
\caption{Results for $D=16$ and $D=32$ over 30 random seeds.}
\label{tab:lift_full_D16_D32}
\begin{tabular}{c c c c @{\hspace{4em}} c c c}
\hline
\multirow{2}{*}{Seed} 
& \multicolumn{3}{c}{$D=16$} 
& \multicolumn{3}{c}{$D=32$} \\
\cline{2-4}\cline{5-7}
& RMAE ($\times 10^{-2}$) & MDN \%CE & \%VFE
& RMAE ($\times 10^{-2}$) & MDN \%CE & \%VFE \\
\hline
1  & 25.20 & 6.84 & +0.58 & 24.94 & 6.94 & +1.71 \\
2  & 25.45 & 6.49 & -4.06 & 25.53 & 4.51 & -0.24 \\
3  & 25.04 & 1.42 & -0.63 & 25.22 & 0.84 & +0.88 \\
4  & 27.06 & 2.35 & -6.13 & 27.07 & 0.90 & -4.58 \\
5  & 25.12 & 2.88 & -2.74 & 25.04 & 4.98 & +1.61 \\
6  & 25.51 & 9.30 & -1.45 & 25.16 & 8.75 & -0.48 \\
7  & 26.16 & 6.61 & -0.13 & 26.09 & 1.74 & +1.16 \\
8  & 25.23 & 9.01 & -1.62 & 25.23 & 10.56 & +3.91 \\
9  & 24.92 & 14.38 & +0.43 & 24.74 & 14.49 & -0.92 \\
10 & 25.41 & 6.66 & -7.43 & 24.51 & 8.50 & +1.51 \\
11 & 26.11 & 2.48 & -0.63 & 26.28 & 5.02 & +3.69 \\
12 & 25.53 & 9.21 & -0.75 & 25.57 & 6.27 & +1.87 \\
13 & 24.72 & 9.46 & -2.24 & 24.58 & 9.69 & -0.89 \\
14 & 25.84 & 3.95 & -2.01 & 25.70 & 4.58 & +2.08 \\
15 & 25.22 & 6.25 & +1.68 & 25.61 & 7.91 & -1.63 \\
16 & 24.39 & 4.53 & +0.65 & 24.19 & 6.13 & +0.99 \\
17 & 23.21 & 1.54 & -2.02 & 23.41 & 6.13 & -0.98 \\
18 & 25.40 & 7.36 & -1.28 & 25.70 & 10.59 & +2.39 \\
19 & 24.99 & 6.94 & -0.07 & 25.36 & 7.39 & +1.41 \\
20 & 24.57 & 3.46 & +1.78 & 24.61 & 1.17 & +1.80 \\
21 & 25.39 & 7.50 & -0.71 & 25.31 & 5.03 & -1.12 \\
22 & 24.95 & 4.90 & +1.07 & 24.98 & 8.07 & +1.51 \\
23 & 24.80 & 2.45 & +2.28 & 24.70 & 3.43 & +2.38 \\
24 & 26.43 & 3.36 & -0.59 & 26.23 & 2.94 & +0.88 \\
25 & 25.21 & 7.42 & -0.41 & 25.01 & 10.34 & -0.14 \\
26 & 25.46 & 8.79 & -2.52 & 25.31 & 5.76 & +0.15 \\
27 & 25.81 & 4.71 & -2.16 & 25.95 & 5.66 & -1.40 \\
28 & 25.94 & 7.56 & +1.80 & 25.96 & 7.09 & +1.07 \\
29 & 24.66 & 2.82 & +0.26 & 25.06 & 2.59 & -0.15 \\
30 & 25.07 & 12.86 & -1.46 & 24.98 & 12.76 & +0.81 \\
\hline
\end{tabular}
\end{table}

\begin{table}[h]
\centering
\footnotesize
\setlength{\tabcolsep}{3.5pt}
\renewcommand{\arraystretch}{0.98}
\caption{Results for $D=64$ and $D=128$ over 30 random seeds.}
\label{tab:lift_full_D64_D128}
\begin{tabular}{c c c c @{\hspace{4em}} c c c}
\hline
\multirow{2}{*}{Seed} 
& \multicolumn{3}{c}{$D=64$} 
& \multicolumn{3}{c}{$D=128$} \\
\cline{2-4}\cline{5-7}
& RMAE ($\times 10^{-2}$) & MDN \%CE & \%VFE
& RMAE ($\times 10^{-2}$) & MDN \%CE & \%VFE \\
\hline
1  & 25.17 & 7.91 & +1.61 & 25.36 & 6.32 & +2.53 \\
2  & 25.17 & 5.32 & +0.79 & 25.39 & 5.74 & +0.89 \\
3  & 25.06 & 3.04 & +2.18 & 24.97 & 2.55 & +0.80 \\
4  & 26.55 & 1.84 & +0.24 & 26.13 & 1.94 & +1.63 \\
5  & 25.48 & 4.13 & +0.96 & 25.19 & 4.61 & +1.76 \\
6  & 25.19 & 9.37 & +0.70 & 25.28 & 6.77 & -0.32 \\
7  & 26.10 & 3.79 & +2.24 & 26.01 & 2.49 & +1.92 \\
8  & 24.92 & 8.95 & +3.47 & 25.00 & 9.15 & +2.80 \\
9  & 24.80 & 14.04 & -0.28 & 24.76 & 16.38 & +0.32 \\
10 & 24.51 & 9.55 & +1.42 & 24.60 & 11.89 & +2.08 \\
11 & 26.10 & 3.91 & +3.49 & 26.03 & 4.49 & +2.64 \\
12 & 25.65 & 4.48 & +1.95 & 25.68 & 5.17 & +1.93 \\
13 & 24.97 & 16.07 & -0.36 & 24.58 & 13.13 & +0.95 \\
14 & 25.82 & 3.19 & +1.61 & 25.50 & 4.10 & +0.15 \\
15 & 25.24 & 8.00 & +3.39 & 25.38 & 7.12 & +2.92 \\
16 & 24.10 & 5.73 & +2.07 & 24.28 & 7.14 & +2.36 \\
17 & 23.28 & 6.21 & -1.59 & 23.08 & 2.90 & +0.22 \\
18 & 25.68 & 10.11 & +1.85 & 25.70 & 9.04 & +2.60 \\
19 & 25.15 & 5.97 & +2.07 & 25.11 & 7.18 & +1.33 \\
20 & 24.83 & 1.47 & +2.42 & 24.33 & 1.83 & +1.80 \\
21 & 25.37 & 6.45 & +0.19 & 25.38 & 6.06 & +0.59 \\
22 & 24.79 & 8.85 & +1.15 & 24.77 & 8.47 & +0.58 \\
23 & 24.66 & 4.34 & +1.42 & 24.89 & 1.57 & -1.37 \\
24 & 26.58 & 5.33 & +0.95 & 26.14 & 4.37 & +1.78 \\
25 & 24.90 & 6.48 & +0.78 & 24.97 & 5.78 & +1.56 \\
26 & 25.40 & 9.35 & -0.25 & 25.30 & 4.47 & +0.60 \\
27 & 25.84 & 5.78 & +1.73 & 25.46 & 5.70 & +1.63 \\
28 & 25.83 & 5.55 & +2.14 & 25.92 & 4.94 & +2.69 \\
29 & 24.66 & 4.44 & +0.93 & 24.71 & 3.08 & +1.90 \\
30 & 24.74 & 11.90 & +1.65 & 24.77 & 9.59 & -0.64 \\
\hline
\end{tabular}
\end{table}

\end{document}

%% file: math_commands.tex
\usepackage{amsmath,amsfonts,bm}

\def\eqref#1{equation~\ref{#1}}
\def\1{\bm{1}}

\DeclareMathAlphabet{\mathsfit}{\encodingdefault}{\sfdefault}{m}{sl}
\SetMathAlphabet{\mathsfit}{bold}{\encodingdefault}{\sfdefault}{bx}{n}